\documentclass[conference]{IEEEtran}
\usepackage{times}
\usepackage[numbers,sort&compress]{natbib}
\usepackage{multicol}
\usepackage[bookmarks=true]{hyperref}

\usepackage[T1]{fontenc}
\usepackage{url}
\usepackage{booktabs}
\usepackage{amsmath,amssymb,mathtools}
\usepackage{xcolor}
\usepackage{graphicx}
\usepackage{capt-of}
\usepackage{pifont}
\usepackage{microtype}
\usepackage[capitalize,noabbrev]{cleveref}

\newcommand{\vggto}{VGGT-$\Omega$}
\newcommand{\vggtx}{VGGT-X}
\newcommand{\crosstwo}{CROSS~2}
\newcommand{\pnp}{CROSS~2 PnP}
\newcommand{\SE}{\mathrm{SE}}
\newcommand{\T}[1]{\mathbf{T}_{#1}}
\newcommand{\X}[1]{\hat{\mathbf{X}}_{#1}}
\DeclareMathOperator{\trans}{trans}
\DeclareMathOperator*{\med}{med}
\newcommand{\xmark}{\ding{55}}
\newcommand{\figfile}[2]{\IfFileExists{#1}{\includegraphics[width=#2]{#1}}{\fbox{\parbox[c][2.5cm][c]{\dimexpr#2-2\fboxsep-2\fboxrule}{\centering\footnotesize missing: \detokenize{#1}}}}}

\crefname{section}{Sec.}{Secs.}
\Crefname{section}{Section}{Sections}
\crefname{figure}{Fig.}{Figs.}
\crefname{table}{Table}{Tables}
\crefname{appendix}{App.}{Apps.}

\title{CROSS 2: Multi-Session Mapping\\with Change-Robust Relocalization}

\author{\IEEEauthorblockN{Jiaming Wang\IEEEauthorrefmark{1},
Jizhuo Chen\IEEEauthorrefmark{1},
Zhiwei Xue\IEEEauthorrefmark{1},
Volodymyr Shcherbyna\IEEEauthorrefmark{2},
Linh K\"{a}stner\IEEEauthorrefmark{2} and
Harold Soh\IEEEauthorrefmark{1}}
\IEEEauthorblockA{\IEEEauthorrefmark{1}National University of Singapore\qquad
\IEEEauthorrefmark{2}Singapore Management University}}

\begin{document}
% title block with the page-1 teaser (typeset here, so the teaser is Fig. 1)
\twocolumn[{%
  \renewcommand\twocolumn[1][]{#1}%
  \maketitle
  \begin{center}
    \figfile{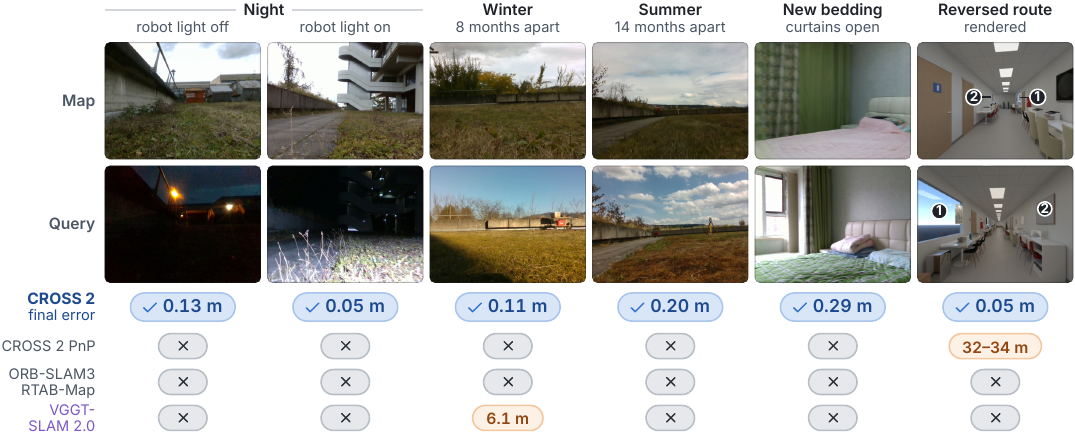}{\textwidth}
    \captionof{figure}{\textbf{\crosstwo{} relocalizes a robot in a stored map at night, across seasons, after indoor
    change and from the opposite direction, in trials where feature-based systems and VGGT-SLAM~2.0 fail.} Each column
    is a 10\,s trial that starts without a pose: a map frame of the same place (top) and a frame of the trial (bottom).
    Columns 1--4: ROVER, mapped in September; 5: OpenLORIS; 6: rendered and driven in reverse (\ding{202} and
    \ding{203} mark the same points). The rows below give the final position error of monocular \crosstwo{} and the
    outcome of each baseline: blue, correct; orange, wrong; $\times$, no pose. \pnp{} is \crosstwo{} with the feature
    matching and PnP of CROSS. Over all trials of these sessions, \crosstwo{} succeeds in 89--97\% per session, \pnp{} in
    8--89\%, ORB-SLAM3 and RTAB-Map in 0--68\%, and VGGT-SLAM~2.0 in 0--42\%.}
    \label{fig:teaser}
  \end{center}
  \vspace{6pt}
}]

\begin{abstract}
Relocalization that is robust to changes in illumination, season and scene layout enables map reuse across sessions and
rapid recovery from tracking failures, such as those caused by sensor outages or textureless environments. We present
\crosstwo{}, a multi-session mapping system that builds on CROSS, a topological memory that maintains multiple pose
hypotheses in $\SE(3)$ and filters them over time. \crosstwo{} estimates relative poses with \vggtx{}, a geometric
foundation model that we fine-tune for cross-session registration and covisibility prediction, recovers the metric scale
of each forward pass from onboard measurements, and verifies each registration statistically before it enters the map.
The model proposes registrations where conventional feature matching fails, and temporal verification, which accepts a
registration only after it is consistent with the robot's motion and the map, removes most of its confident errors in
perceptually aliased environments. On ROVER, across 14 months and at night, \crosstwo{} with odometry relocalizes in
95--96\% of the trials, compared with 76\% with feature matching in the same system, 53\% for CROSS and at most 33\% for
other SLAM systems, and over all real datasets 94--96\% of the poses it returns are correct. It also ends every mapping run with one map, whereas
nearly half of the ORB-SLAM3 maps become fragmented or fail. In a real robot experiment with a quadruped that mapped
1.5\,km of indoor and outdoor routes, it relocalizes in 96--99.5\% of 207 trials.
Project website \url{https://jiaming.im/CROSS/}.
\end{abstract}

\IEEEpeerreviewmaketitle

%======================================================================================================================
\section{Introduction}
\label{sec:intro}

In this work, we focus on the problem of \emph{relocalization}: the ability to estimate a robot's pose in an existing
map from its current observations. Relocalization is critical to real-world robots for three reasons. First, it enables
rapid recovery from tracking failures caused by sharp turns, textureless environments, or sensor outages. Without such
recovery, a mapping session may fragment into disconnected maps. Second, relocalization in previously mapped regions
enables loop closure, correcting accumulated drift and improving map accuracy~\cite{cadena2016past}. Third,
relocalization robust to changes in illumination, objects, and seasons enables map reuse across sessions, which is
essential for long-term robotic deployment in ever-changing environments~\cite{churchill2013experience,cross1}.

Existing SLAM systems struggle to achieve high relocalization success under substantial appearance changes.
Feature-based systems~\cite{campos2021orb,labbe2019rtab} relocalize by matching local features against retrieved
keyframes, but such matching often fails under appearance changes, such as day-to-night transitions
(\cref{fig:matching}a). Recent geometric foundation models~\cite{wang2025vggt,wang2026vggtomega} are considerably more
robust to appearance changes, enabling SLAM systems built upon them~\cite{vggtslam2,chen2026lingbotmap,wang2026amb3rslam}
to register views where conventional feature matching fails. However, reliably distinguishing correct from incorrect
registrations remains challenging for these methods. In our experiments, LingBot-Map, which accepts every registration
predicted by its foundation model, frequently returns incorrect poses. In contrast, VGGT-SLAM~2.0 and AMB3R-SLAM employ
stringent verification criteria that maintain high precision but reject many valid registrations, and loosening their
acceptance thresholds adds few correct poses (\cref{sec:precision}). Thus, existing systems fail to fully translate the
robustness of geometric foundation models into reliable relocalization.

\begin{figure*}[t]
  \centering
  \figfile{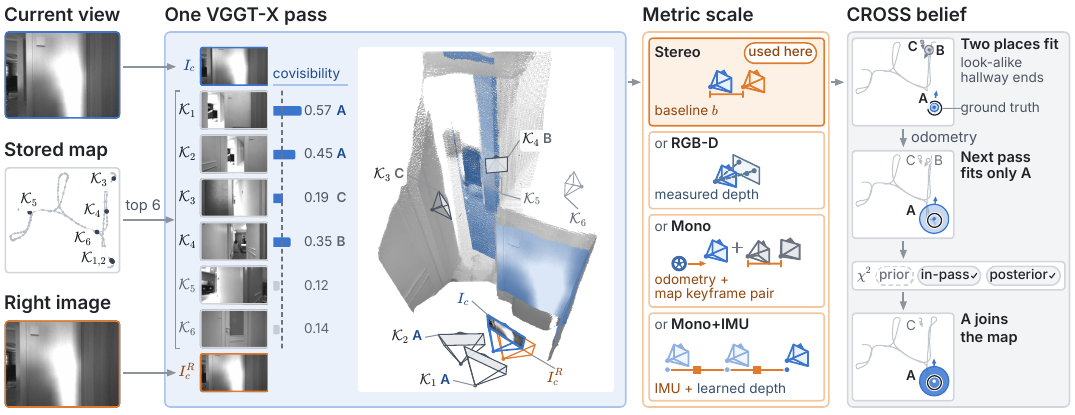}{\textwidth}
  \caption{\textbf{One \vggtx{} pass registers the current view to six retrieved keyframes, onboard sensors recover its
  metric scale, and the belief maintains competing pose hypotheses until a subsequent pass confirms one.} A real trial
  of stereo \crosstwo{} (OpenLORIS home1-4 in the home1-1 map) that starts without a pose. At 0.5\,s, the pass places
  $I_c$, the keyframes and the right image $I_c^R$ in one frame (render with depth predicted for every view), and the
  stereo baseline fixes its scale (other modes: \cref{fig:modes}). $\mathcal{K}_1$ and $\mathcal{K}_2$ place $I_c$ at the
  true place (A), and $\mathcal{K}_4$ and $\mathcal{K}_3$ at the far end of the same hallway, about 6\,m away and facing
  the other way (B, C); $\mathcal{K}_5$ and $\mathcal{K}_6$ fall below the covisibility gate (dashed). Right: the belief at
  0.5, 0.6 and 0.7\,s, with disc area for weight and arrows for heading (the remaining weight keeps the session in its own
  frame). The subsequent pass supports only A, which passes the in-pass and posterior $\chi^2$ tests (the prior test has
  no verdict before the session is linked to the map) and joins the map 0.15\,m from the ground truth (black ring). Blue:
  \crosstwo{} (light blue: earlier frames); orange: metric scale; gray: the stored map and the parts kept from CROSS;
  steel: depth.}
  \label{fig:overview}
\end{figure*}

In this paper, we present \crosstwo{} (\cref{fig:overview}), a topological mapping system capable of robust
relocalization even under severe appearance changes. It builds on CROSS~\cite{cross1}, which generates pose hypotheses
from keyframes retrieved via place recognition~\cite{ali2024boq} and accepts them only after establishing temporal
consistency with the robot's motion. However, CROSS relies on local feature matching and PnP for relative pose
estimation, inheriting their sensitivity to appearance changes. We therefore replace the feature-based pose estimator
with a geometric foundation model. This replacement raises three challenges: (a)~the model predicts relative poses even
between images with no visual overlap, (b)~it can produce confidently incorrect predictions in perceptually aliased
places, and (c)~its predicted poses are only defined up to an arbitrary scale. We address these challenges by
(i)~developing \vggtx{} upon \vggto{}~\cite{wang2026vggtomega} through training with hard negatives and introducing a
covisibility prediction head (\cref{sec:covis,sec:finetune}), (ii)~statistically verifying pose hypotheses before
incorporating them into the map (\cref{sec:backend}), and (iii)~recovering metric scale from physical measurements
available to the robot: RGB-D depth, the stereo baseline, or, for monocular cameras, motion estimates from odometry or an
IMU together with the relative poses stored in the map (\cref{sec:scale}).

Three insights underlie this design. First, a geometric foundation model and temporal verification complement each
other. The model proposes registrations where feature matching finds too few correspondences, and the verification
rejects its confident errors, which acceptance thresholds on single registrations do not separate reliably from correct
registrations, by judging each registration against the robot's motion and the map over later observations. Second, the relative poses
that one forward pass predicts share a single scale, so one metric measurement anywhere in the pass, such as measured
depth, the stereo baseline, odometry, the stored map or an IMU, makes all of them metric. Third, the registration that
relocalizes the robot also serves within a session. It closes loops between views of a place seen from different
directions, and together with an IMU it keeps tracking through dark and textureless views where feature-based odometry
loses track, so that a mapping session does not fragment.

We evaluate \crosstwo{} on two real multi-session datasets, OpenLORIS~\cite{shi2020openloris} and
ROVER~\cite{schmidt2025rover}, on KITTI~\cite{geiger2012kitti} for mapping, on SimChange, a rendered benchmark with
controlled changes, and in a real robot experiment with a quadruped. We compare it with ORB-SLAM3, RTAB-Map, four SLAM
systems built on geometric foundation models, the released CROSS, and \pnp{}, a control that differs from \crosstwo{}
only in its relative-pose estimator. On ROVER, \crosstwo{} relocalizes in 95--96\% of the trials with odometry, compared
with 76\% for \pnp{}, 53\% for CROSS and at most 33\% for the other systems, and in the real robot experiment in
96--99.5\% of the trials, compared with 87\% for \pnp{} and at most 57\% for the other systems. With a stereo or RGB-D camera, 94--96\% of the poses it returns are correct,
more than for ORB-SLAM3 and RTAB-Map, and with odometry its trajectories deviate from metric scale by 0.8--0.9\% on
average. Within a session, it closes loops that \pnp{} misses, and it ends every mapping run with one map.

We make the following contributions:
\begin{itemize}
  \item \crosstwo{}, a multi-session mapping system that uses a geometric foundation model as the relative-pose
  estimator of a change-robust topological memory, with metric scale for RGB-D, stereo, monocular and visual-inertial
  sensor configurations (\cref{sec:pass,sec:scale});
  \item \vggtx{}, a version of \vggto{} fine-tuned for cross-session registration with hard negatives and a calibrated
  covisibility head, and a statistically verified back end that rejects most of its confident errors before they enter
  the map (\cref{sec:covis,sec:finetune,sec:backend});
  \item an evaluation on real and rendered multi-session data and in a real robot experiment, with analyses of which
  changes break which systems, why acceptance thresholds cannot replace temporal verification, and how relocalization
  affects loop closure and tracking failures within a session (\cref{sec:experiments}).
\end{itemize}
The code, configurations, the \vggtx{} weights and the benchmark results are publicly
available.\footnote{\url{https://github.com/jiaming-ai/CROSS}} Two companion reports describe large-scale mapping with
GPS and maps shared between cameras~\cite{cross3}, and the deployment of the system with a remote GPU~\cite{crosscloud}.

%======================================================================================================================
\section{Related Work}
\label{sec:related}

\subsection{Relocalization in multi-session maps}

Multi-session SLAM systems keep the maps of earlier sessions and join a new session to them when they detect a revisit.
ORB-SLAM3 stores sessions as separate maps of an atlas and merges them after a verified place-recognition
detection~\cite{campos2021orb,elvira2019atlas}, and RTAB-Map links sessions through loop closures in its
graph~\cite{labbe2019rtab,labbe2018multisession}. Systems for several sessions or robots, such as
maplab~2.0~\cite{cramariuc2023maplab2} and Kimera-Multi~\cite{tian2022kimeramulti}, merge maps in the same way, and
anchor nodes~\cite{kim2010anchor,mcdonald2013multisession} give each session its own reference frame until it is joined.
All of them detect revisits with appearance-based retrieval~\cite{galvezlopez2012dbow,arandjelovic2016netvlad,ali2024boq}
and estimate the relative pose from matched local
features~\cite{lowe2004sift,rublee2011orb,detone2018superpoint,sarlin2020superglue,lindenberger2023lightglue,potje2024xfeat},
as does hierarchical localization~\cite{sarlin2019hloc}. Long-term localization
benchmarks~\cite{sattler2018benchmarking,toft2022longterm} have shown that this matching step is the weak link under
day--night and seasonal change: modern descriptors often retrieve the correct place~\cite{lowry2016vpr,berton2025megaloc},
but too few local features match to compute a pose. Experience-based navigation~\cite{churchill2013experience} addresses
this problem by storing several appearances of each place, which requires visiting each place under each condition
first.

Topological systems instead accumulate place recognition over time, by matching image
sequences~\cite{milford2012seqslam} or with a Bayesian filter over discrete places or route
positions~\cite{cummins2008fabmap2,maddern2011catslam,xu2021topometric,suomela2024placenav}. This filtering suppresses
single wrong matches, but it yields a place instead of a metric pose. CROSS~\cite{cross1} carries the temporal filtering
of topological systems over to continuous $\SE(3)$ pose hypotheses, but it still estimates the poses from local features.
We keep this filter, add statistical tests, estimate the poses with a geometric foundation model and measure their scale
with onboard sensors.

\subsection{Geometric foundation models and SLAM}

DUSt3R~\cite{wang2024dust3r} regresses pointmaps for an image pair, and MASt3R~\cite{leroy2024mast3r} adds dense
matching features. VGGT~\cite{wang2025vggt} extends this regression from pairs to many views and predicts their cameras,
depth and points in one pass, and
$\pi^3$~\cite{wang2025pi3}, MapAnything~\cite{keetha2025mapanything}, Depth Anything~3~\cite{lin2026da3} and
\vggto{}~\cite{wang2026vggtomega} extend this line of work, while CUT3R~\cite{wang2025cut3r} and
Spann3R~\cite{wang2025spann3r} process a video frame by frame. Most of these models predict geometry up to an unknown
scale per inference, whereas some, such as MapAnything and the metric models of Depth Anything~3, predict a scale learned
from their training data.

Several SLAM systems build on these models. MASt3R-SLAM~\cite{murai2025mast3r} tracks and closes loops with MASt3R,
VGGT-SLAM~\cite{vggtslam} aligns VGGT submaps on the $\mathrm{SL}(4)$ manifold, and its successor
VGGT-SLAM~2.0~\cite{vggtslam2} runs in real time, while VGGT-Long~\cite{vggtlong} chains submaps over kilometre-scale
drives. LingBot-Map~\cite{chen2026lingbotmap} instead streams frames through a transformer with a geometric context
window, and AMB3R-SLAM~\cite{wang2026amb3rslam}, introduced with the metric-scale AMB3R model~\cite{wang2026amb3r}, runs
Depth Anything~3 models in its released code. These systems target the accuracy and completeness of a single session,
and they accept a registration after a single check or, like LingBot-Map, without one. Closer to our task,
Reloc3r~\cite{dong2025reloc3r} and map-free relocalization~\cite{arnold2022mapfree} estimate the pose of a query relative
to one or a few reference images, but without a persistent map. In contrast, we use a geometric foundation model as the relative-pose estimator of a
persistent map, take its metric scale from relations that the robot measures, and rely on the belief and the back end
to reject wrong registrations.

\subsection{Rejecting wrong associations}

A single wrong loop closure can bend an entire map. Robust back ends therefore reject such closures inside or around the
optimization, for instance with switchable constraints~\cite{sunderhauf2012switchable},
max-mixtures~\cite{olson2013inference}, RRR~\cite{latif2013robust}, pairwise consistency
maximization~\cite{mangelson2018pcm} or graduated non-convexity~\cite{yang2020gnc}. Learned front ends also produce
such closures. Learned matchers can be misled by perceptually aliased structures~\cite{cai2023doppelgangers}, and a
geometric foundation model returns a plausible pose even for images of two different places. Instead of judging each
closure once, CROSS delays commitment until a hypothesis has remained consistent with the motion, and \crosstwo{} adds $\chi^2$ tests against the odometry, against the other references of the same pass and
against the optimized graph, all with one calibrated noise model. In our experience, such tests only work after the
noise model has been calibrated (\cref{sec:backend}).

%======================================================================================================================
\section{Problem Statement}
\label{sec:statement}

We consider a robot that maintains a memory $\mathcal{M}=\{\mathcal{K}_k\}_{k=1}^{N}$ of past observations. Each keyframe
$\mathcal{K}_k$ stores an image and its pose $\T{W\mathcal{K}_k}\in\SE(3)$ in a map frame $W$. The keyframes come from
earlier sessions or from earlier in the current session. Starting from an unknown pose, the robot records images and,
depending on its sensors, depth, the images of a second camera, odometry or inertial measurements, which we collect up to
time $t$ in $\mathcal{Z}_{1:t}$. A relocalization system estimates the pose of the current camera $c$ in the map frame or
reports it as unknown,
\begin{equation}
  \hat{\mathbf{T}}_{Wc}=f(\mathcal{M},\mathcal{Z}_{1:t})\in\SE(3)\cup\{\varnothing\}.
  \label{eq:problem}
\end{equation}
A returned pose is correct if its position lies within a distance $\delta$ of the true one. We measure success, the share
of trials that end with a correct pose, and precision, the share of returned poses that are correct. Since an incorrect
pose corrupts the map and any plans built on it, we seek high success at a precision at least comparable to that of
feature-based systems.

Unlike visual place recognition (VPR)~\cite{lowry2016vpr}, which only decides which stored image shows the current place,
relocalization returns a metric pose that can directly correct the tracking or close a loop. Given a keyframe
$\mathcal{K}_k$ that overlaps the current view, the pose follows as $\T{Wc}=\T{W\mathcal{K}_k}\T{\mathcal{K}_kc}$, and the
core of the problem is to estimate the relative pose $\T{\mathcal{K}_kc}$ under environmental change and to decide when to
trust it.

Most SLAM systems prioritize tracking accuracy, with relatively limited relocalization
capabilities~\cite{wang2026topobench}. To avoid incorrect pose estimates, they reject many valid revisits, resulting in
low relocalization success (\cref{tab:main}). This not only limits map reuse across sessions but also hinders recovery
from tracking failures, such as in textureless environments, under poor illumination, or after sensor outages, leading to
fragmented maps. We study relocalization that achieves both high success and high precision, even under substantial
environmental changes such as changes in illumination, object arrangements, or seasons. Such relocalization enables
reliable map reuse across sessions and rapid recovery from temporary tracking failures or sensor outages within a
session, preventing map fragmentation.

%======================================================================================================================
\section{Method}
\label{sec:method}

\Cref{fig:overview} gives an overview of \crosstwo{}. We first summarize CROSS (\cref{sec:background}) and then describe
the components shared by all sensor modes: how one forward pass of \vggtx{} yields relative poses (\cref{sec:pass}), how
we estimate whether a retrieved keyframe overlaps the current view (\cref{sec:covis}), and how we fine-tune the model for
registration across sessions (\cref{sec:finetune}). \Cref{sec:scale} explains how each sensor mode makes the poses
metric, and \cref{sec:backend} describes the verified back end.

\subsection{Background: CROSS}
\label{sec:background}

CROSS~\cite{cross1} stores a sparse graph of keyframes, each with an image, a global descriptor and a pose, and represents
the robot pose $x_t\in\SE(3)$ as a Gaussian mixture in the tangent space. Each mixture component is a
\emph{hypothesis}, a trajectory branch consistent with the sensor observations so far. At each frame, the mixture is
propagated with the odometry increment. At an \emph{observation}, CROSS retrieves candidate map keyframes
$\{\mathcal{K}_i\}$ with a BoQ descriptor~\cite{ali2024boq} and estimates for each one the pose $\T{\mathcal{K}_ic}$ of the
current camera $c$ together with a confidence $c_i$. Composing $\T{\mathcal{K}_ic}$ with the pose of the keyframe yields
pose proposals, which are clustered and fused with the propagated mixture, and a proposal far from all components spawns
a new hypothesis. The confidences also set the measurement noise and decide when the current frame becomes a new
keyframe.

A hypothesis that remains more likely than the tracked one over several observations is accepted as a relocalization or a
loop closure, after which pose-graph optimization (PGO) merges the branches and updates the map. The components after
the relative-pose estimator use only $\T{\mathcal{K}_ic}$ and $c_i$, whatever produced them. In CROSS, they come from
XFeat features~\cite{potje2024xfeat} matched by LightGlue~\cite{lindenberger2023lightglue}, lifted to 3-D with the depth of
the keyframe and solved by EPnP~\cite{lepetit2009ep} in RANSAC~\cite{fischler1981ransac}, with $c_i$ derived from the
inlier count. Under substantial appearance change these matches become scarce, so the belief receives no proposal at the
true place. \crosstwo{} replaces this estimator (\cref{sec:pass,sec:scale}) and adds the verified back end
(\cref{sec:backend}). We keep the PnP estimator as a control: \emph{\pnp{}} denotes the original estimator combined with
the new back end, which also includes the changes to the belief and retrieval described in a companion
report~\cite{cross3}.

\subsection{Relative poses from one forward pass}
\label{sec:pass}

\vggto{}~\cite{wang2026vggtomega} maps a set of $S$ images to camera-to-world poses $\X{s}\in\SE(3)$ and depth maps
$\hat D_s$, $s=0,\dots,S-1$, which are expressed in one coordinate frame chosen by the model. For two views $a$ and $b$ of
the same pass,
\begin{equation}
  \X{a}^{-1}\X{b}=\begin{bmatrix}\mathbf{R}_{ab}&\mathbf{t}_{ab}/s^\star\\\mathbf{0}&1\end{bmatrix},
  \label{eq:gauge}
\end{equation}
where $(\mathbf{R}_{ab},\mathbf{t}_{ab})$ is the metric relative pose and $s^\star>0$ is a scale shared by all views of the
pass. As a result, rotations can be used directly, and a single metric length anywhere in the pass determines all
translations. However, the scale depends on the content of the pass and can change from one pass to the next, so if we
registered the current view to each keyframe in a separate pass, each relative pose would have a different scale.

We therefore register all keyframes jointly. An observation builds one pass (\cref{fig:modes}), in which the current
image $I_c$ comes first and serves as the reference view. It is followed by up to $B=6$ retrieved keyframes, in retrieval
order, and then by the views that a sensor mode adds to measure the scale (\cref{sec:scale}). After the pass, we rescale
all camera centres about $I_c$ by the metric scale $\hat s$ of the pass, which gives poses $\tilde{\mathbf{X}}_s$, and we
take
\begin{equation}
  \T{\mathcal{K}_ic}=\tilde{\mathbf{X}}_{\mathcal{K}_i}^{-1}\,\tilde{\mathbf{X}}_c
  \label{eq:relpose}
\end{equation}
as the metric measurement of keyframe $i$.

The joint registration has a second benefit: the pass also predicts the relative poses among the keyframes. The back end
compares these predictions with the map to reject wrong references (\cref{sec:backend}), and a monocular camera uses them
to recover the scale (\cref{sec:mono}). We use six keyframes per pass because four reduced the localization recall in the
OpenLORIS corridor (\cref{sec:ablations}), and each additional image adds computation time.

\subsection{Covisibility}
\label{sec:covis}

CROSS uses the number of PnP inliers as a confidence to weight measurements, to decide when the current view becomes a
keyframe and to accumulate evidence for a hypothesis. A geometric foundation model, however, returns a pose for any two
images, whether they overlap or not, and therefore requires a different confidence measure. A first score uses only the
predictions of the pass. For keyframe $i$, we unproject a grid $G_i$ of confident pixels with the predicted depth $\hat
D_i$, transform the resulting points $\mathbf{x}_p$ into the current camera with the predicted relative pose, and compute
the fraction of points that project inside the image $\mathcal{I}$ with a depth consistent with the prediction for the
current view,
\begin{equation}
  c_i=\frac{1}{|G_i|}\sum_{p\in G_i}\mathbb{1}\Big[\mathbf{u}_p\in\mathcal{I}\ \wedge\
  \big|z_c(\mathbf{x}_p)-\hat D_c(\mathbf{u}_p)\big|\le\epsilon\,\hat D_c(\mathbf{u}_p)\Big],
  \label{eq:covis}
\end{equation}
where $\mathbf{u}_p=\pi_c(\mathbf{x}_p)$ is the projection and $z_c$ the depth in the current camera. This score plays the
role of the PnP inlier ratio and does not require metric scale. It is low when the keyframe shows a different part of the
scene, and also when the model registered the two views inconsistently.

The geometric score, however, requires the depth head for every keyframe, which costs time, and in our offline tests it
separated overlapping from non-overlapping pairs less well than a learned score. We therefore add a lightweight
covisibility head to the model, which maps the camera and register tokens of each view to an embedding and scores pairs
of embeddings with a symmetric MLP. We train the head on the symmetric overlap of two views (\cref{sec:finetune}), which
differs from the one-way score for which the thresholds of CROSS were tuned. Used directly, its probabilities are
compressed outdoors, so fewer references pass the gate and relocalization success on ROVER drops
(\cref{sec:ablations}). We therefore map its output onto the expected geometric score with isotonic
regression~\cite{zadrozny2002isotonic}, fitted on held-out training windows, and keep the thresholds of the geometric
score. With the calibrated head, the pass no longer needs the depth head for the keyframes. A keyframe is used as a
reference if $c_i$ exceeds a gate, the current view becomes a keyframe if no reference reaches a higher overlap, and a pass
with two strongly covisible references counts as additional evidence for its hypothesis, so that a short but clear
overlap can relocalize the robot quickly. \Cref{app:impl} lists the thresholds.

\subsection{\texorpdfstring{\vggtx{}: fine-tuning \vggto{} for cross-session registration}{VGGT-X: fine-tuning VGGT-Omega for cross-session registration}}
\label{sec:finetune}

Relocalization requires two abilities that the released \vggto{} lacks: registering a query to keyframes recorded under
another condition, for example a night image to day keyframes, and recognizing when a retrieved keyframe shows a
different place. On cross-session pairs of OpenLORIS, for example, its pose accuracy is low (\cref{tab:finetune}), likely
because its training windows mostly contain views from a single session. We fine-tune the model for both tasks, while
preserving the single-session accuracy that mapping requires, and call the result \vggtx{}.

\textit{Cross-session windows.} We treat sessions of the same place that share one world frame as separate sequences, for
example the day, night and season variants of TartanAir~\cite{wang2020tartanair}, the weather variants of Virtual
KITTI~2~\cite{cabon2020vkitti2}, the reference and query recordings of Map-free~\cite{arnold2022mapfree}, and segments of
indoor scans. A cross-session training window contains a query frame from one session and frames of the same place from
other sessions, with nearby cameras and similar viewing directions. In some windows, all references come from a single
distant place instead, which simulates a wrong retrieval. The training data comprise 22 public datasets, and the
benchmark datasets and eleven further evaluation sets are held out.

\textit{Hard negatives.} To teach the model that visually similar places need not overlap, we replace some frames of a
window by small groups of frames from another place. Half of these groups are \emph{hard negatives}, taken from the places
whose global descriptor, computed with the image encoder of the model, is closest to that of the query, which
approximates the perceptually aliased places that retrieval proposes at test time. We insert negatives in groups because
a single negative can be identified without comparing views, as the only frame that matches nothing else. The
covisibility label of a pair is the fraction of one view that reprojects into the other with consistent depth,
symmetrized with the minimum and set to zero for different places.

\textit{Preserving single-session accuracy.} When we fine-tuned all transformer blocks on this mixture, cross-session
accuracy improved, but single-session pose accuracy on ETH3D~\cite{schops2017eth3d} dropped substantially
(\cref{sec:ablations}). We prevent this catastrophic forgetting with three measures. First, we freeze the image encoder
and the early transformer blocks and distil the outputs of the released model. Second, we rescale the ground-truth depth
of each window to the gauge of the model before computing the loss, because the depth unit of the released model differs
between datasets and an unaligned loss distorts it. Third, we blend the fine-tuned weights with the released ones,
following WiSE-FT~\cite{wortsman2022wise}, which provides a smooth trade-off between cross-session and single-session
accuracy. The resulting model retains the accuracy of the released model on held-out single-session
data and registers views across sessions more reliably (\cref{tab:finetune}). \Cref{app:impl} lists the training stages
and data.

\subsection{Metric scale in each sensor mode}
\label{sec:scale}

\begin{table}[t]
  \centering
  \caption{\textbf{Sensor modes of \crosstwo{}.} Views in the \vggtx{} pass besides the current image $I_c$ and up to six
  retrieved keyframes, and the source of the metric scale. $I_c^R$: right image; $I_{\mathrm{prev}}$: image of the
  previous observation; $I_m$, $I_{kf}$: last measured frame and keyframe of the window graph. The inertial modes score
  covisibility geometrically, the others with the calibrated head.}
  \label{tab:modes}
  \footnotesize
  \setlength{\tabcolsep}{3pt}
  \begin{tabular}{@{}lll@{}}
    \toprule
    mode & added views & metric scale \\
    \midrule
    RGB-D + odom.  & --                                & measured depth of $I_c$ \\
    stereo + odom. & $I_c^R$                           & stereo baseline \\
    mono + odom.   & $I_{\mathrm{prev}}$               & odometry, map keyframe pairs \\
    stereo + IMU   & $I_m$, $I_{kf}$, $I_c^R$          & stereo depth, window graph \\
    mono + IMU     & $I_m$, $I_{kf}$                   & window graph, map keyframe pairs \\
    \midrule
    \pnp{} (RGB-D) & \multicolumn{2}{l}{PnP per keyframe, scaled by its depth} \\
    \bottomrule
  \end{tabular}
\end{table}

\begin{figure}[t]
  \centering
  \figfile{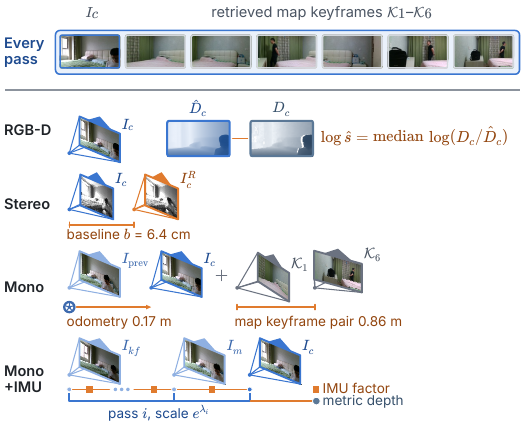}{\columnwidth}
  \caption{\textbf{Every pass holds the current view and up to six retrieved keyframes, and the sensor mode decides what
  fixes its metric scale.} Each row shows the views that fix the scale in one mode and, in orange, the relation that
  sets it: measured against predicted depth (RGB-D); the calibrated baseline to the right image $I_c^R$ (stereo); the
  odometry since the previous observation $I_{\mathrm{prev}}$ and the relative pose that the map stores for two
  retrieved keyframes (mono); and IMU factors between the frames of a window graph, in which learned metric depth
  observes the log-scale $\lambda_i$ of each pass (mono + IMU). Light blue: earlier frames of the session; gray: map
  keyframes; steel: depth. Real OpenLORIS frames ($I_c$ from home1-2; keyframes from home1-1, with ground-truth poses in
  place of a stored map); $I_{\mathrm{prev}}$, $I_m$ and $I_{kf}$ are the frames 0.17\,m, 0.3\,s and 2.1\,s before $I_c$.}
  \label{fig:modes}
\end{figure}

Following \cref{eq:gauge}, each sensor mode adds to the pass the views that carry an onboard metric measurement
(\cref{tab:modes,fig:modes}). \crosstwo{} supports five modes: an RGB-D, a stereo or a monocular camera with robot
odometry, and a stereo or a monocular camera with an IMU instead of odometry. Each mode also obtains its motion between
observations from a local source, such as wheel or leg odometry, a stereo-inertial odometry like
Basalt~\cite{usenko2020basalt}, or, with an IMU, the window graph of \cref{sec:imu}. When a pass yields no valid scale, it
returns no measurement, and the belief performs a motion-only update, as CROSS does when PnP finds too few inliers.

\textit{RGB-D.}
\label{sec:rgbd}
An RGB-D camera measures the scale directly. We run the pass on the colour images of the current view and the keyframes,
and compare the predicted depth $\hat D_c$ of the current view with its measured depth $D_c$,
\begin{equation}
  \hat s=\exp\Big(\med_{p\in\Omega}\ \log\frac{D_c(p)}{\hat D_c(p)}\Big),
  \label{eq:depthscale}
\end{equation}
where $\Omega$ is the set of pixels with a valid depth measurement and a model confidence in the upper half. A view with
too few such pixels yields no measurement. Since only the current view needs depth, the stored keyframes require only
colour images. Moreover, PnP requires depth at its matched keypoints, whereas this estimate uses depth wherever the sensor
provides it. The RGB-D mode thus processes the same images, depth and odometry as \pnp{}, with the same back end apart
from the in-pass test, which requires a multi-view pass. The released code provides both RGB-D estimators.

\textit{Stereo.}
\label{sec:stereo}
A stereo camera provides a known baseline. Inferring the left and right images in separate passes would give them two
incompatible gauges, so we place the right image $I_c^R$ in the same pass as the left image and the keyframes. The ratio
between the calibrated baseline $\mathbf{t}^{\mathrm{rig}}$ and the predicted one then gives the scale,
\begin{equation}
  \hat s=\frac{\lVert\mathbf{t}^{\mathrm{rig}}\rVert}{\lVert\trans(\X{c}^{-1}\X{c^R})\rVert}.
  \label{eq:ratio}
\end{equation}
Because a misregistered right image still produces a ratio, we reject the pass when the predicted rotation or baseline
direction between the two images disagrees with the calibration. A short baseline can also bias this ratio when the scene
is far away. The back end therefore tracks the median ratio $\rho$ of measured to odometry translations over short
verified chains, and every \vggtx{} mode divides the scale of later passes by $\rho$. The correction matters most for the
short stereo baseline: on KITTI~06, for example, $\rho$ converges to 0.82, and re-optimizing the map with corrected
lengths reduced its error by about 40\%.

\textit{Monocular.}
\label{sec:mono}
A monocular camera provides no baseline, so we use pairs of views with a known metric translation, which we call
\emph{anchors}. Anchor $j$ relates two views $(a_j,b_j)$ of the pass by a known translation $\mathbf{t}_j$ and yields the
scale sample $s_j=\lVert\mathbf{t}_j\rVert/\lVert\trans(\X{a_j}^{-1}\X{b_j})\rVert$. An \emph{odometry anchor} adds the
image of the previous observation to the pass, with the odometry since then as its translation. Because this pair spans
only the short motion between two observations, its sample carries no accumulated odometry drift. \emph{Map anchors} are
pairs of retrieved keyframes with a relative pose stored in the map, which allows a relocalizing robot to recover the
scale from the map itself. We fuse the samples robustly in log space, since scale errors are multiplicative,
\begin{equation}
  \log\hat s=\arg\min_\ell\sum_j w_j\,h(\ell-\log s_j),
  \label{eq:anchors}
\end{equation}
where $h$ is the Huber loss~\cite{huber1964robust} and the weight $w_j$ increases with the predicted baseline of the pair
and decreases with its rotation error and with the deviation of $\log s_j$ from the median. The spread of the samples
inflates the translation noise of all measurements of the pass, so that a distant keyframe measured through an uncertain
scale acts as a weak constraint.

Map anchors fail in one characteristic way. A keyframe that overlaps no other view of the pass is placed at an arbitrary
position, and all map anchors that involve it inherit this error, so they agree with each other on a wrong scale. On one
OpenLORIS home sequence, for instance, the fused scale was about seven times too large, although the samples agreed
closely. We therefore keep a map anchor only if its two keyframes overlap each other in both directions, a filter that
improved monocular localization on our indoor validation queries (\cref{tab:ablations}).

\textit{With an IMU.}
\label{sec:imu}
Between relocalizations, a camera without odometry still requires metric motion. With an IMU, we estimate the scale of
each pass jointly with the motion in a sliding-window factor graph over the most recent visual measurements. Each node
$i$ holds a rotation $\mathbf{R}_i$, a position $\mathbf{p}_i$, a velocity $\mathbf{v}_i$ and the log-scale $\lambda_i$
(metres per model unit) of its pass, and the window also estimates gravity, the gyroscope and accelerometer biases, and a
log-bias $\beta$ of the learned depth prior. Each measurement pass contains the current frame, the last measured frame
$I_m$ and a keyframe $I_{kf}$ about 2\,s older, and it contributes relative-pose factors between its views, expressed in
the units of the pass,
\begin{equation}
  \mathbf{r}_{ab}=e^{-\lambda_i}\,\mathbf{R}_a^\top(\mathbf{p}_b-\mathbf{p}_a)-\hat{\mathbf{t}}_{ab},
  \label{eq:relt}
\end{equation}
so that each pass keeps its own gauge. IMU preintegration factors~\cite{forster2017preintegration} connect consecutive
nodes, and a frame that appears in two passes links their log-scales through the median ratio of its two predicted depth
maps; we call this factor a \emph{gauge link}.

Since metric scale is only weakly observable from the IMU under insufficient motion excitation, metric depth anchors the
log-scales. With a stereo camera, semi-global matching~\cite{hirschmuller2008sgbm} of the current pair observes
$\lambda_i$. With a monocular camera, learned metric depth observes $\lambda_i+\beta$, where the slowly drifting bias
$\beta$ absorbs the error of the learned model, which was off by a factor of 1.9 on ROVER. This depth can come from a
metric-scale head trained on \vggtx{}, which requires no additional network, or from a pretrained model such as Depth
Anything~3~\cite{lin2026da3}, which we use in our experiments. For stereo cameras, we use semi-global matching rather than
the baseline predicted in the pass, because on KITTI the predicted baseline underestimated the scale by 12--33\%, whereas
semi-global matching remained within 4\%.

Two gates reject passes that are inconsistent with the IMU. The first compares the rotation of the pass with the
integrated gyroscope. The second checks its translation against the IMU prediction, but only while the gyroscope has
recently agreed with vision, so that the IMU overrules vision only while it is itself reliable. In the inertial modes, the
passes of the back end keep the stereo pair (stereo) or add the latest metric motion of the graph as an odometry anchor
next to the map anchors (monocular).

\subsection{A statistically verified back end}
\label{sec:backend}

Both estimators can return wrong poses in repetitive places. PnP typically fails by finding too few inliers, but repeated
structures can produce a consistent set of wrong matches, and a geometric foundation model, in addition, returns a
plausible pose with a high covisibility score for any perceptually aliased place. The temporal filtering of CROSS rejects
many of these errors by requiring a hypothesis to remain more likely than the tracked one over several observations.
However, in repetitive environments such as arcades and corridors, a wrong place can remain consistent with the motion
for several steps, so we also test each visual edge before it enters the pose graph. The tests are independent of the
estimator, and \pnp{} uses them as well, except for the in-pass test, which requires a multi-view pass. Each test compares
the residual of an edge with its expected noise, so it can reject an incorrect edge only if this expected noise matches
the actual error.

\textit{A calibrated noise model.} When we compared the standard deviations that the original back end assigned to its
edges with their actual errors on rendered sequences with ground truth, the assigned values were 20 to 60 times too
large. With such covariances, any measurement passes any test, and no true loop is significant enough to correct the
graph. We therefore model the standard deviation of a visual edge as growing linearly with the distance $d$ between its
two views, $\sigma_{\mathrm{v}}=a+b\,d$, and that of an odometry edge as proportional to the motion $L$ that it integrates
from $n$ readings, $\sigma_{\mathrm{o}}=k\,L/\sqrt{n}$. We fitted the constants once on rendered sequences and use the
same values on all datasets and on the real robot. A fixed calibration, however, rejected about 40\% of the true edges at
night, where the registrations are noisier. To adapt to such conditions, we scale $\sigma_{\mathrm{v}}$ online by the
median normalized innovation of the recent edges,
\begin{equation}
  \kappa=\min\Big(\max\Big(1,\ \med_k\lVert\mathbf{r}_k\rVert_{\Sigma_k}/m\Big),\ 5\Big),
  \label{eq:kappa}
\end{equation}
where $\lVert\mathbf{r}_k\rVert_{\Sigma_k}$ is the Mahalanobis norm of the residual of edge $k$ in the prior test and $m$
is its median under the calibrated model, separately along and across the viewing direction. Thus, $\kappa$ remains 1
while the calibration is valid and increases with the registration noise. When we re-optimized the recorded graphs of
the rendered sequences offline with calibrated covariances and a Huber kernel, the maps became 1.8 to 3.6 times more
accurate than those of the original online system.

\textit{Three tests at one level.} All three tests compare the Mahalanobis distance of a residual with the same $\chi^2$
threshold. The \emph{prior test} checks a measurement against the relative pose that the odometry chain predicts between
the referenced keyframe and the current frame, with the covariance of the chain compounded along the path. In a
relocalization session, the prediction for a map keyframe runs through a verified edge to the stored map. A consistent
measurement updates the tracked hypothesis, even when it lies far from the belief because the odometry has drifted,
whereas an inconsistent one cannot update it. The \emph{in-pass test} requires the relative poses that the pass predicts
between its references to match those stored in the map, and it keeps the most consistent subset of references. This test
rejects, for example, a neighbouring arcade bay that the wide prior of a long loop still admits: a wrong reference
disagrees with the other references of its pass by 5 to 14\,m in median. The \emph{posterior test} re-optimizes the graph
with Gaussian odometry factors and Huber visual factors when a new edge has a significant residual, and it quarantines
new edges that remain outliers. This quarantine matters in practice. On a cloister sequence, four aliased edges 17\,m off
passed the prior test, and their Huber-weighted influence alone left an error of 9.5\,m.

On rendered sequences with injected aliased loops 3--15\,m off, the prior test accepted all true loop edges, and the
posterior test rejected all false ones. Edges within a session also pass a rotation test, which rejected 51 of 52 aliased
or reversed corridor loops on OpenLORIS and kept all 2,199 true loops of two KITTI sequences. Finally, under the
\emph{placement rule}, a relocalization session is merged into the stored map only after its placement has been supported
over several steps and clearly more often than any competing placement, which removes about 40\% of the wrong
relocalizations of stereo \crosstwo{} at the cost of a few correct ones (\cref{sec:ablations}).

\textit{Mapping sessions.} In the original CROSS, a session without a stored map treated a loop like a relocalization. An
aliased place could spawn a hypothesis, and after this hypothesis had outscored the tracked one for a few steps, it
replaced the map from the branch point, without optimization or verification. On OpenLORIS, adopting a hypothesis without
a test displaced parts of RGB-D maps by 7 to 14\,m. In \crosstwo{}, mapping sessions instead close loops only through the
verified tests: a true revisit passes the prior test and closes the loop directly, as all 4,061 loop measurements on
KITTI~00 did. Without a loop closure, a map therefore equals its
odometry, which lets us measure what loop closures contribute (\cref{sec:loops}).

\textit{Odometry scale guard.} An external odometry can fail with a wrong scale. On a ROVER night sequence, for example, a
stereo-inertial odometry diverged to many times the true speed. When the visual estimate is metric by itself, as in the
stereo mode or the RGB-D mode, the back end compares measured and odometry translations over short chains. If their
median ratio leaves a band around its long-term value in two consecutive windows, and the speed reported by the odometry
changed in the same direction, the odometry is rescaled and its edges receive a scale-error covariance. On that night
sequence, the guard reduced the stereo map error from 38.9 to 1.9\,m, and over all benchmark runs it was triggered on no
other sequence. A monocular camera takes its scale from the odometry and the map, so it cannot detect such a fault.

\subsection{Real-time operation}
\label{sec:realtime}

We propagate the belief at the camera rate, but run an observation only after a minimum motion or a few frames, and the
other steps take about 3\,ms. Within an observation, the computation is dominated by the pass. To accelerate it, we cache
the image tokens of map keyframes, evaluate the depth head only where it is needed, compile the transformer blocks, keep
the filter state on the CPU, and capture the pass in CUDA graphs. With these optimizations, an observation with an
eight-image pass takes 93\,ms on an RTX~5090 (95th percentile 104\,ms), of which the pass takes 75\,ms, and relocalization
success on 90 validation trials changes by at most one trial. Since observations are triggered by motion, every mode
processes a query session at 15 to 40 frames per second (\cref{sec:runtime}).

%======================================================================================================================
\section{Experiments}
\label{sec:experiments}

Our experiments address five questions. First, does the learned estimator relocalize where feature matching fails, and
why (\cref{sec:main,sec:registration})? Second, where does the precision of \crosstwo{} come from, and can the baselines
reach it by adjusting their acceptance thresholds (\cref{sec:precision})? Third, how accurate is the metric scale in
each sensor mode (\cref{sec:scale-exp})? Fourth, does robust relocalization also improve mapping within a session,
through loop closures and where feature tracking fails (\cref{sec:loops,sec:tracking})? Finally, does \crosstwo{} carry
over to a real robot of our own (\cref{sec:robot})? We then analyze the design choices, the runtime and the remaining
failures.

\subsection{Setup}
\label{sec:setup}

\textit{Tracks.} We evaluate all systems with one protocol and three tracks. T1 (mapping) measures the absolute
trajectory error (ATE, RMSE)~\cite{sturm2012tum} of the final trajectory after $\SE(3)$ alignment, or after
$\mathrm{Sim}(3)$ alignment for monocular systems without metric input. We call a run \emph{broken} when it fails, that
is, crashes or covers less than 80\% of the frames, or when it ends with a fragmented map. For all systems, we also
report the scale error, the median of $\max(s,1/s)-1$ over the finished sequences of a dataset for the scale $s$ of a
$\mathrm{Sim}(3)$ fit, averaged over KITTI, OpenLORIS and ROVER.

T2 (multi-session localization) runs a query session once in a map from another session, without an initial pose, and
reports the localization recall LR, the fraction of frames whose pose in the map frame lies within a threshold of the
ground truth. T3 (relocalization), our main track, starts an independent 10\,s trial every 5\,s of each query session.
Each trial loads the map, starts without a pose and succeeds if its final position lies within a threshold of the pose
implied by the map, so that map drift does not count as a relocalization error. We report success at 1\,m indoors and
3\,m outdoors, and the appendix also gives 2\,m and 5\,m. A pose counts only after the system has joined the stored map,
and we score only trials in which the robot moves and the map covers its position.

\textit{Datasets.} We use KITTI~\cite{geiger2012kitti} (ten odometry sequences) for T1 only.
OpenLORIS-Scene~\cite{shi2020openloris} contains 22 indoor sequences of five scenes (office, corridor, home, cafe and
market), recorded on different days with people, moved furniture and changing illumination, and provides 17 map--query
pairs and 215 relocalization trials. On ROVER~\cite{schmidt2025rover}, a daylight map of a campus, recorded in September
2024, is queried by four sessions recorded 5 to 14 months before the map and by three recorded on the day before the
map, at dusk, at night, and at night with the robot's lamp, which yields 1,020 trials. SimChange adds 43 rendered query
sessions of three scenes with controlled changes (774 trials). In the real robot experiment (\cref{sec:robot}), a
quadruped relocalizes in 207 trials after changes in illumination and object arrangement.

\begin{figure*}[t]
  \centering
  \figfile{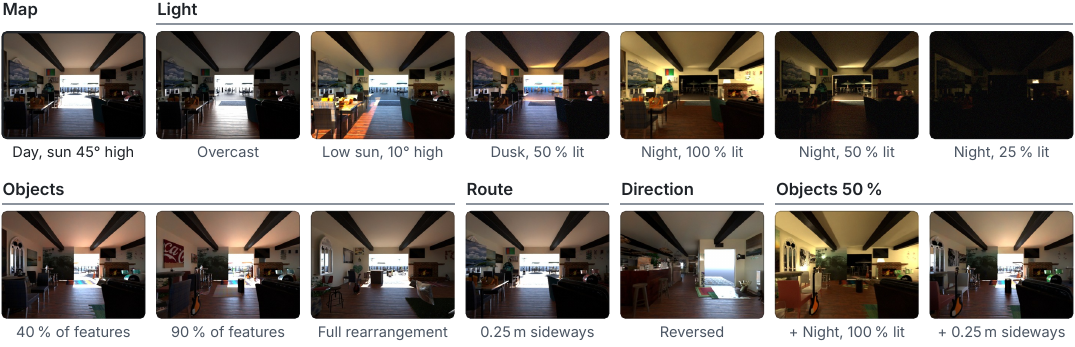}{\textwidth}
  \caption{\textbf{SimChange changes one factor at a time, or a stated combination: light, objects, route and direction.}
  One place of the restaurant scene in the map traversal (outlined) and the nearest frame of each query traversal;
  Reversed faces back. Percentages are targets for the share of the route lit by lamps and the share of image features on
  changed objects. All images pass through a camera model with auto-exposure, motion blur and sensor noise.}
  \label{fig:simchange}
\end{figure*}

\textit{SimChange.} Real multi-session datasets fix the amount of change between map and query, and they typically
change many factors at once. A new season, for example, alters vegetation, illumination, parked cars and the route at
the same time. SimChange instead renders several traversals of the same scene, and each query differs from the map in
one factor or in a stated combination of factors (\cref{fig:simchange}). Each frame has exact ground truth in a
coordinate frame shared by all traversals, and all systems receive the same images, IMU data and odometry.

We render each traversal through a camera model with auto-exposure, motion blur and sensor noise, and we illuminate the
scenes physically, with the sun at different elevations, an overcast sky, dusk, and night with all, half or a quarter
of the room lamps switched on. Objects change by a measured share of the image features of each map view, and queries
can also deviate from the map route or traverse it in reverse. We use a house and a waterfront restaurant from
HSSD~\cite{khanna2023hssd} and a procedurally generated lab corridor, with 14 or 15 queries each. In a test with
identical viewpoints, these changes reduce night views to a median of 7--19 verified SIFT matches per frame, close to
the 9--16 matches of the real datasets. However, revisits without change still match much better than real ones, so
SimChange remains easier than real data.

\textit{Sensors and odometry.} On OpenLORIS and ROVER, the RGB-D setup uses the colour camera and depth of the
RealSense D435i, the stereo setup uses the rectified T265 fisheye pair, and the monocular setup uses the same D435i colour
camera as RGB-D. Monocular \crosstwo{} and \pnp{} thus process the same images with the same odometry, and RGB-D
\crosstwo{} additionally shares the measured depth with \pnp{}. On KITTI and SimChange, the RGB-D rows take depth from
semi-global matching of the stereo pair. The external odometry is the wheel odometry of the robot on OpenLORIS, dead
reckoning from the OXTS unit without GPS on KITTI, and ground truth with added noise on ROVER and SimChange. In the IMU
rows, the IMU of the camera feeds the window graph. All \crosstwo{} runs use the released configuration of their mode,
with synchronous pose-graph optimization for reproducibility and an outdoor setting (larger clustering radii and a lower
covisibility gate) on KITTI and ROVER.

\textit{Baselines.} We compare with the feature-based systems ORB-SLAM3~\cite{campos2021orb}, with its multi-map atlas,
and RTAB-Map~\cite{labbe2019rtab}. The main comparison runs both with an IMU, ORB-SLAM3 in its visual-inertial mode and
RTAB-Map with its own visual-inertial odometry, and the appendix lists every other configuration, including RTAB-Map with
the external odometry. We also compare with four SLAM systems built on geometric foundation models:
VGGT-SLAM~2.0~\cite{vggtslam2}, LingBot-Map~\cite{chen2026lingbotmap}, AMB3R-SLAM~\cite{wang2026amb3rslam}, a preprint
whose released code we run with its Depth Anything~3 models, and MASt3R-SLAM~\cite{murai2025mast3r}. Since MASt3R-SLAM
holds at most 512 keyframes and fails on all ROVER sessions, we report it only in the appendix. As a control, \pnp{}
combines the original estimator of CROSS with our back end and differs from \crosstwo{} only in the estimator. We also
evaluate the released implementation of the original CROSS~\cite{cross1}, which uses the original back end.

The learned systems cannot store and reload a map. We therefore save the state that each of them reaches at the end of
the map session and restore it at the start of every trial, which then runs as a new session without a pose
(\cref{app:impl}). A query pose counts after a loop closure or relocalization has linked the query to the map, and for
VGGT-SLAM~2.0 we read this link from its log. LingBot-Map has no step that links a query to the map, so all of its poses
count. We evaluate VGGT-SLAM~2.0, LingBot-Map and monocular AMB3R-SLAM on every trial of OpenLORIS, ROVER and the real robot
experiment. MASt3R-SLAM, the stereo and RGB-D configurations of AMB3R-SLAM in the appendix, and all four systems on
SimChange run on five evenly spaced trials per query session.

All baselines use their published default settings with the calibration of each dataset, with four changes. ORB-SLAM3
extracts 2,000 features per image with lower FAST thresholds than its example settings, and its visual-inertial runs
initialize the IMU quickly and allow place recognition as soon as the IMU is initialized, so that a 10\,s trial can join
a stored map. RTAB-Map accepts a loop closure with 15 inliers instead of its default of 20, and AMB3R-SLAM uses stereo
depth from 0.3\,m instead of 3\,m. Each number in our evaluation comes from a single run, and we compare systems trial by
trial with an exact McNemar test~\cite{mcnemar1947}. Since consecutive trials overlap by half, the $p$-values and the
Wilson intervals of our figures are approximate.

\begin{table*}[t]
  \centering
  \caption{\textbf{Mapping and relocalization.} Broken runs end in fragmented maps or fail (of the 30 OpenLORIS and ROVER
  sequences). The scale error is $\max(s,1/s)-1$ for the scale $s$ of a $\mathrm{Sim}(3)$ fit, averaged over the median of
  KITTI, OpenLORIS and ROVER (above 100\% as the factor $\max(s,1/s)$). The ATE is the RMSE of the final trajectory over
  the runs that do not fail ($\mathrm{Sim}(3)$-aligned for the monocular baselines). Relocalization success is the share of
  trials that end within 1\,m of the true pose indoors and 3\,m outdoors, and overall is its mean over the three datasets.
  Precision is the share of returned poses within these thresholds, pooled over the trials of the three datasets. Odom.:
  the odometry of the dataset or the robot.}
  \label{tab:main}
  \footnotesize
  \setlength{\tabcolsep}{4.2pt}
  \begin{tabular}{@{}lccccccccc@{}}
    \toprule
    & \multicolumn{4}{c}{mapping} & \multicolumn{5}{c}{relocalization} \\
    \cmidrule(lr){2-5}\cmidrule(l){6-10}
    & & & \multicolumn{2}{c}{ATE (m)} & & & & & \\
    \cmidrule(lr){4-5}
    system & broken & scale error & OpenLORIS & ROVER & OpenLORIS & ROVER & real robot & overall & precision \\
    \midrule
    \crosstwo{} (RGB-D + odom.)          & 0/30 & \textbf{0.8\%} & 0.67 & 0.10 & 0.73 & 0.95 & \textbf{0.995} & \textbf{0.89} & 0.94 \\
    \crosstwo{} (stereo + odom.)         & 0/30 & 0.9\% & 0.82 & \textbf{0.09} & 0.76 & \textbf{0.96} & 0.966 & \textbf{0.89} & \textbf{0.96} \\
    \crosstwo{} (mono + odom.)           & 0/30 & \textbf{0.8\%} & 0.66 & \textbf{0.09} & 0.72 & \textbf{0.96} & 0.976 & 0.88 & 0.95 \\
    \crosstwo{} (stereo + IMU)           & 0/30 & 3.0\% & 0.67 & 2.09 & \textbf{0.77} & 0.95 & 0.961 & \textbf{0.89} & \textbf{0.96} \\
    \crosstwo{} (mono + IMU)             & 0/30 & 8.3\% & 0.64 & 6.64 & 0.67 & 0.69 & 0.957 & 0.77 & 0.78 \\
    \midrule
    \pnp{} (RGB-D + odom.)               & 0/30 & 0.9\% & 0.76 & 0.14 & 0.59 & 0.76 & 0.874 & 0.74 & 0.95 \\
    CROSS~\cite{cross1} (RGB-D + odom.)  & 0/30 & 9.7\% & 2.69 & 6.55 & 0.17 & 0.53 & 0.053 & 0.25 & 0.75 \\
    \midrule
    ORB-SLAM3 (stereo + IMU)             & 11/30 & 5.4$\times$ & \textbf{0.54} & 76.41 & 0.23 & 0.22 & 0.179 & 0.21 & 0.87 \\
    ORB-SLAM3 (RGB-D + IMU)              & 17/30 & 3.8$\times$ & 3.39 & 33.48 & 0.25 & 0.00 & 0.159 & 0.14 & 0.76 \\
    RTAB-Map (stereo + IMU)              & 2/30 & 3.8\% & 4.49 & 0.82 & 0.28 & 0.10 & 0.077 & 0.15 & 0.84 \\
    RTAB-Map (RGB-D + IMU)               & 2/30 & 7.2\% & 5.07 & 3.39 & 0.29 & 0.13 & 0.087 & 0.17 & 0.85 \\
    \midrule
    VGGT-SLAM 2.0 (mono)                 & 5/30 & 26$\times$ & 3.51 & 3.49 & 0.35 & 0.23 & 0.570 & 0.38 & 0.88 \\
    LingBot-Map (mono)                   & 0/30 & 11$\times$ & 3.36 & 4.49 & 0.29 & 0.33 & 0.053 & 0.22 & 0.28 \\
    AMB3R-SLAM (mono)                    & 0/30 & 36\% & 1.94 & 2.26 & 0.23 & 0.27 & 0.155 & 0.22 & 0.94 \\
    \bottomrule
  \end{tabular}
\end{table*}

\subsection{Main results}
\label{sec:main}

\Cref{tab:main} summarizes the results. \crosstwo{} relocalizes far more often than any other system: in 88--89\% of the
trials overall with odometry or with a stereo camera and an IMU, compared with 74\% for \pnp{} and at most 38\% for the
baselines. With a stereo camera, it also reaches the highest precision (96\%). In mapping, \crosstwo{} recovers the
metric scale at least as accurately as RTAB-Map and far more accurately than ORB-SLAM3 with an IMU and the SLAM systems
built on learned models, and every one of its mapping runs ends with one map. With odometry, it builds the most accurate maps on ROVER. On OpenLORIS,
only stereo-inertial ORB-SLAM3 is more accurate, but 11 of its 30 runs break.

We observe the same ranking in the other tracks (\cref{app:tables}). In whole-session localization (T2), \crosstwo{} with odometry
localizes 99\% of the ROVER frames and 65--72\% of the OpenLORIS frames, compared with 98\% and 45\% for \pnp{} and at
most 64\% and 23\% for the feature-based baselines. Over a whole ROVER session, \pnp{} eventually joins the map and then
tracks it, whereas a 10\,s trial likely leaves it too few chances. On SimChange, where rendered views remain more
matchable than real ones, every mode of \crosstwo{} relocalizes in at least 95\% of the trials, compared with 94\% for
\pnp{} and at most 79\% for the baselines.

The released implementation of the original CROSS relocalizes in 17\% of the OpenLORIS trials and in 53\% of the ROVER
trials, whereas \pnp{}, which combines the same estimator with the new back end, relocalizes in 59\% and 76\%. We
therefore attribute the first part of the improvement over CROSS to the new back end and belief, and the rest, 13--18
points on OpenLORIS and 19--20 on ROVER, to the learned estimator. The original back end even leaves its maps less
accurate than the odometry they start from (2.2 times the ATE on OpenLORIS, median), because it accepts edges that tear
or bend the map. In the real robot experiment, such edges distort the maps of both routes so severely that the original
CROSS relocalizes in only 5\% of the trials.

\subsection{Registration under appearance change}
\label{sec:registration}

\begin{figure}[t]
  \centering
  \figfile{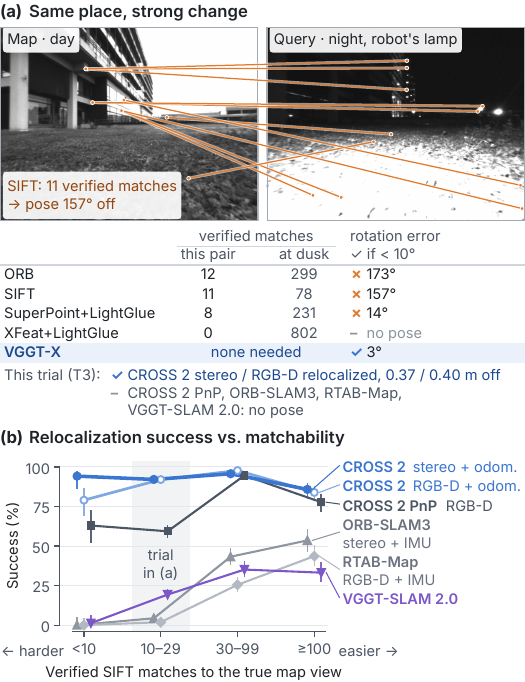}{\columnwidth}
  \caption{\textbf{When strong change leaves few correct feature matches, systems that rely on them relocalize far less
  often, while \crosstwo{} keeps relocalizing.} (a)~A day map image and a night query of the same place on ROVER (T265
  camera, robot lamp on, 0.18\,m apart), with the 11 SIFT matches that pass RANSAC. The table lists the verified matches of this
  pair and of a dusk query at the same place, and whether the relative pose of this pair is within $10^\circ$. (b)~Relocalization success at the lower threshold in the real trials of
  OpenLORIS and ROVER against the number of verified SIFT matches with the map at the true place; bars are 95\% Wilson
  intervals.}
  \label{fig:matching}
\end{figure}

\textit{The role of the estimator.} To test whether \vggtx{} registers views across appearance change better than
feature matching, we compare \crosstwo{} with \pnp{} in the RGB-D mode, where both systems use the same images, depth,
odometry and back end, apart from the in-pass test. On ROVER, \crosstwo{} relocalizes in 95\% of the trials and \pnp{}
in 76\% (211 trials won and 12 lost, $p<10^{-47}$), and on OpenLORIS in 73\% and 59\% (38 won and 7 lost, $p<10^{-5}$).
The monocular mode, which uses the same colour camera without depth, gives the same result. In contrast, a monocular
variant that predicts metric depth with Depth Anything~3 and estimates two-view poses in a separate back end relocalizes
no more often than \pnp{} (69\% on ROVER, 59\% on OpenLORIS). Learned depth therefore does not explain the improvement,
which we attribute to the multi-view registration of \vggtx{}.

\textit{Sensitivity to feature matches.} To measure how matchable each trial is independently of the systems, we count
the verified SIFT matches between its views and the map at the true place (\cref{fig:matching}b). More than half of the
real trials have fewer than 30 such matches. In these trials, ORB-SLAM3 and RTAB-Map relocalize in at most 4\% of the
cases, compared with 29--47\% in the other trials. \pnp{} is more tolerant (60\% and 88\%), likely because XFeat
features matched by LightGlue~\cite{potje2024xfeat,lindenberger2023lightglue} still find correspondences where SIFT finds
few. In contrast, \crosstwo{} with odometry is substantially less sensitive to the number of matches, with 90--92\%
success below 30 matches and 92--93\% above.

The SLAM systems built on learned models lose half or more of their success below 30 matches (VGGT-SLAM~2.0: 17\% and
34\%, LingBot-Map: 19\% and 47\%), and AMB3R-SLAM, which retrieves loop candidates with a bag of binary
words~\cite{galvezlopez2012dbow}, loses nearly all of it (6\% and 51\%). Many matches, moreover, do not guarantee
relocalization for the feature-based systems. Even in the trials with 100 or more verified matches, the two
feature-based baselines of \cref{fig:matching}b relocalize in only 54\% and 44\% of the cases.
ORB-SLAM3 merges a new session into its atlas only after a place-recognition candidate has been confirmed in several
covisible keyframes, and RTAB-Map needs a loop closure that passes its feature check, so a 10\,s trial likely leaves them
too few chances to join the map. CROSS, in contrast, accumulates the evidence of each observation in its belief.

\begin{figure*}[t]
  \centering
  \figfile{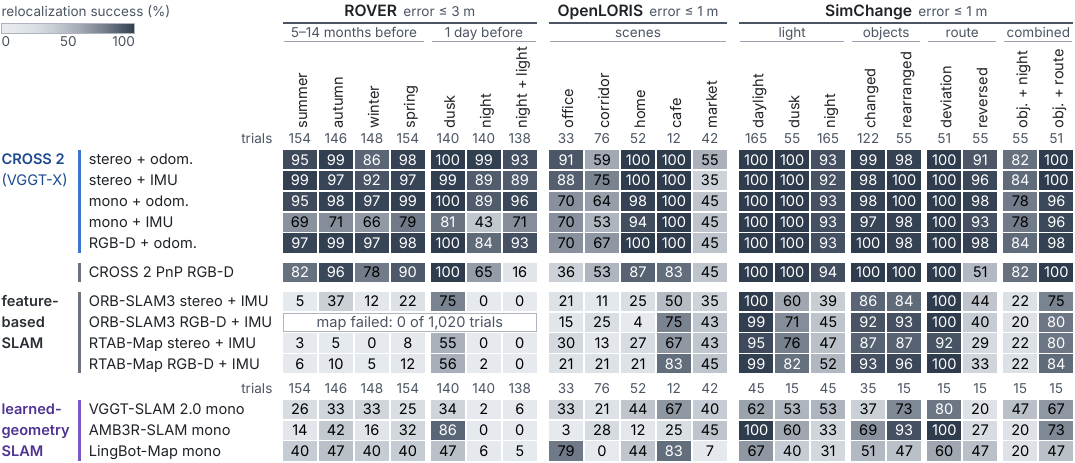}{\textwidth}
  \caption{\textbf{On ROVER across seasons and at night, and on reversed SimChange routes, feature-based SLAM loses most
  trials, whereas \crosstwo{} with odometry relocalizes in at least 84\% of them.} Each cell gives the T3 success at the
  lower threshold (3\,m on ROVER, 1\,m on OpenLORIS and SimChange) over the trials counted above its column. SimChange
  columns pool the factors of \cref{fig:simchange} over three scenes, where the learned-geometry SLAM systems run five
  trials per query session. The ROVER map of RGB-D-inertial ORB-SLAM3 fails, so none of its ROVER trials succeeds.}
  \label{fig:conditions}
\end{figure*}

\textit{Effect of the type of change.} \Cref{fig:conditions} breaks relocalization success down by condition. On ROVER,
\crosstwo{} with odometry and \pnp{} succeed in all trials at dusk, recorded one day before the map. The gap between them
opens across the seasons, where \crosstwo{} relocalizes in 86--99\% of the trials and \pnp{} in 78--96\%, and it is
largest at night with the robot's lamp, where \pnp{} relocalizes in 16\% of the trials and \crosstwo{} in 93--96\%.
Surprisingly, switching on the lamp makes \pnp{} worse (65\% without it), even though the images become brighter. Apart
from RGB-D-inertial ORB-SLAM3, whose ROVER map fails, the feature-based baselines succeed most often at dusk, fail almost
always at night, and lose most daylight trials recorded 5 to 14 months before the map, where seasonal changes of
vegetation and surfaces likely remove their matches.

On OpenLORIS, we see the largest improvement in the office, a small room in which \pnp{} relocalizes in 36\% of the trials
and stereo \crosstwo{} in 91\%. On SimChange, \pnp{} performs as well as \crosstwo{} under changes of illumination and
objects, and it falls behind only when the route is traversed in reverse (51\% compared with 91--98\%). A reversed
traversal leaves few surfaces that are seen from similar directions, which local features likely require. The
feature-based baselines lose about half of the trials at night and most of those on reversed routes, while object changes
alone cost them little. Object changes combined with night are the hardest condition for \crosstwo{} and the feature-based
baselines, and \crosstwo{} relocalizes there in 78--84\% of the trials, compared with 20--22\% for the baselines.

\begin{table}[t]
  \centering
  \caption{\textbf{Same images and depth, different estimator.} Relative poses on a phone (RGB and LiDAR depth) over nine
  day, dusk and night walks, compared with ARKit, for 3,542 pairs 2--30\,s apart: fraction of pairs with a pose (ret.),
  median errors (90th percentile in brackets), absolute log ratio of translation lengths, and success within 0.25\,m and
  $2^\circ$. Bottom: four walks with all LiDAR points.}
  \label{tab:rgbd}
  \footnotesize
  \setlength{\tabcolsep}{1.8pt}
  \begin{tabular}{@{}lccccc@{}}
    \toprule
    estimator & ret. & rot. & transl.\ (m) & length & succ. \\
    \midrule
    RGB-D, \vggtx{} + depth & \textbf{0.97} & 0.34$^\circ$ & \textbf{0.08} (\textbf{0.21}) & \textbf{2.4\%} & \textbf{0.91} \\
    stereo, \vggtx{}        & \textbf{0.97} & \textbf{0.32}$^\circ$ & 0.13 (0.34) & 4.3\% & 0.76 \\
    RGB-D, PnP              & 0.26 & 1.60$^\circ$ & 0.49 (2.68) & 7.5\% & 0.07 \\
    \midrule
    RGB-D, \vggtx{} + depth (all depth) & \textbf{0.98} & \textbf{0.36}$^\circ$ & \textbf{0.08} (\textbf{0.23}) & \textbf{2.4\%} & \textbf{0.89} \\
    RGB-D, PnP (all depth)  & 0.80 & 1.39$^\circ$ & 0.53 (1.76) & 11.9\% & 0.21 \\
    \bottomrule
  \end{tabular}
\end{table}

\textit{Same depth, different estimator.} The RGB-D mode also allows a controlled comparison at the level of single
relative poses. We ran it on a phone, using its colour camera, LiDAR depth and ARKit odometry, over nine walks across a
campus at midday, dusk and night~\cite{cross3}, and compared relative poses between frames 2--30\,s apart with ARKit
(\cref{tab:rgbd}). PnP returns a pose for only a quarter of the pairs, with a median error of 0.49\,m, whereas \vggtx{}
scaled by the same depth returns a pose for 97\% of them with a median error of 8\,cm. Part of this gap is due to
coverage, because phone LiDAR is sparse outdoors and matched keypoints rarely fall on valid depth. However, when we keep
all LiDAR points, PnP returns a pose for 80\% of the pairs, and its error remains six times larger.

\subsection{Precision through temporal verification}
\label{sec:precision}

\begin{figure}[t]
  \centering
  \figfile{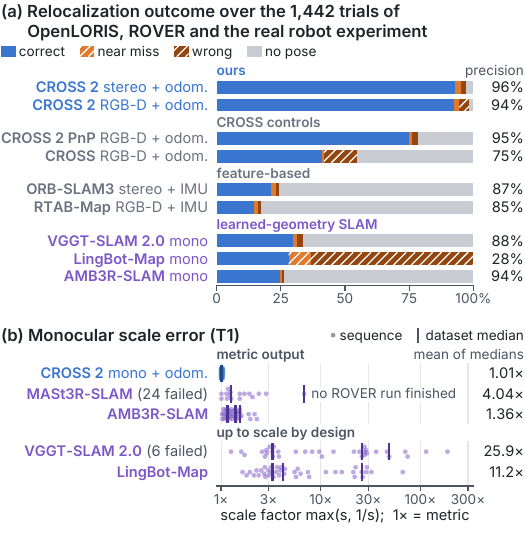}{\columnwidth}
  \caption{\textbf{SLAM systems built on learned geometry either return a pose in few trials or return many wrong poses,
  and their monocular scale is far from metric.} (a)~Outcome of the relocalization trials of OpenLORIS, ROVER and the
  real robot experiment for each system (1,431 trials for the stereo rows): correct (within 1\,m indoors, 3\,m outdoors), near miss (within 2\,m or 5\,m),
  wrong, or no pose. Precision is the share of returned poses that are correct. (b)~Scale factor $\max(s,1/s)$ of a
  $\mathrm{Sim}(3)$ fit to the ground truth for each monocular sequence of KITTI, OpenLORIS and ROVER (T1); ticks mark the
  median per dataset, numbers their mean. +\,odom.: with the odometry of the dataset.}
  \label{fig:learned}
\end{figure}

With odometry or a stereo-inertial setup, 94--96\% of the poses returned by \crosstwo{} are correct (\cref{tab:main}).
This precision exceeds that of ORB-SLAM3 and RTAB-Map, although \crosstwo{} relocalizes at least twice as often on
OpenLORIS and four times as often on ROVER. As \cref{fig:learned}a shows, this precision does not stem
from the model alone. LingBot-Map, which accepts every registration of its model, returns a pose in every trial, but only
28\% of these poses are correct. VGGT-SLAM~2.0 and AMB3R-SLAM verify each loop closure before accepting it and are more
precise (88\% and 94\%), but they return a pose in only 34\% and 26\% of the trials.

In contrast, \pnp{} matches the precision of \crosstwo{} with a different estimator (95\%), which we attribute to the
belief and the tests that both systems share. \Cref{fig:overview} shows a real trial in which they reject registrations to
a perceptually aliased place. The original CROSS, which has the belief but not the tests, is less precise (75\%). Among
the modes of \crosstwo{}, only the monocular-inertial mode has a lower precision (78\%): a quarter of its ROVER poses lie
more than 3\,m off, likely because its scale drifts outdoors (\cref{sec:scale-exp}).

\begin{figure}[t]
  \centering
  \figfile{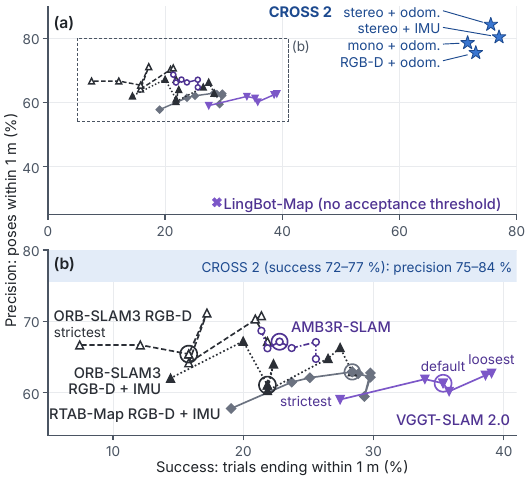}{\columnwidth}
  \caption{\textbf{Sweeping the acceptance threshold of each baseline over its full range moves it along a short curve,
  far from \crosstwo{}.} OpenLORIS relocalization (215 trials) on fixed maps, where only the acceptance threshold changes:
  success (final position within 1\,m) against precision (share of returned poses within 1\,m). (a)~All systems;
  (b)~the dashed box of (a), enlarged. Each curve runs from the strictest setting (left) to the loosest (right). Rings
  mark the settings of our other experiments, stars the modes of \crosstwo{}, which are not swept, and the band in (b)
  their precision. Gray: feature-based SLAM (RGB-D); purple: SLAM built on learned geometry (monocular). Differences of a
  few percentage points are within the noise, since each setting returns only 24 to 134 poses. LingBot-Map has no acceptance threshold.}
  \label{fig:tradeoff}
\end{figure}

\textit{Acceptance thresholds.} Could the baselines reach the success of \crosstwo{} by accepting registrations more
readily? To find out, we swept the acceptance threshold of each baseline over its full range on fixed OpenLORIS maps
(\cref{fig:tradeoff}): the inlier count of RTAB-Map, the match counts and confirmations of ORB-SLAM3, the retrieval
threshold of VGGT-SLAM~2.0, and the residual and overlap gates of AMB3R-SLAM. No setting lifts any of them above 39\%
success, compared with 72--77\% for \crosstwo{}, because 38--67\% of the trials end without a pose even at the loosest
setting. In 110 of its 113 such trials, for example, RTAB-Map retrieves loop-closure candidates, but every candidate fails
its geometric check with no inliers, so its features find no consistent geometry between the changed view and the map.

Tightening the thresholds, in turn, removes mostly correct poses. At the same time, 6--18 registrations to places more
than 10\,m away survive the strictest settings of RTAB-Map, ORB-SLAM3 with an IMU, VGGT-SLAM~2.0 and AMB3R-SLAM, because
they are supported by as many inliers, or by as small a retrieval distance or residual, as correct registrations. Only
visual ORB-SLAM3 becomes more precise as its thresholds tighten, from 94\% to 100\% of its poses within 2\,m (within
1\,m, as in \cref{fig:tradeoff}, it stays at 64--71\%), and even its loosest setting relocalizes in only 22\% of the
trials. Temporal verification instead judges a registration by its consistency with the motion over later observations,
which is how \crosstwo{} attains high success and high precision at once.

\textit{Map linking.} The learned SLAM systems also link a query to the map only through their loop closure or
relocalization, which first retrieves map keyframes by appearance, and this retrieval often fails after strong change.
AMB3R-SLAM, for example, retrieves candidates with DBoW2~\cite{galvezlopez2012dbow}, which in five of the six OpenLORIS
office sessions scored no map frame above its candidate threshold, and over all trials it returns no pose in 74\% of the
cases. VGGT-SLAM~2.0 retrieves with learned descriptors, but its retrieval proposes perceptually aliased places as close
in the embedding as the right ones, which accounts for the 18--20 wrong-place poses that remain at every setting of its
threshold. \crosstwo{} also retrieves by appearance, but it hands the retrieved keyframes to the belief as competing
hypotheses instead of accepting the first registration that passes a check.

\subsection{Metric scale across sensor modes}
\label{sec:scale-exp}

With dataset odometry, the trajectories of \crosstwo{} deviate from metric scale by 0.8--0.9\% on average in the RGB-D,
stereo and monocular modes (\cref{tab:main}). In comparison, the monocular trajectories of VGGT-SLAM~2.0 and LingBot-Map
deviate by factors of 26 and 11 (\cref{fig:learned}b), since these systems normalize the scale of the scene. AMB3R-SLAM
predicts metric depth and has the most accurate monocular trajectories of the three after $\mathrm{Sim}(3)$ alignment,
but this alignment hides a scale error of 36\%. With an IMU instead of odometry, the scale error of the window graph is
3.0\% with a stereo pair and 8.3\% with a monocular camera, similar to the 3.8--7.2\% of RTAB-Map with its visual-inertial
odometry, whereas ORB-SLAM3 diverges with an IMU in seven of its 11 completed ROVER runs.

In mapping, we find that the scale follows the odometry in every mode. The stereo and RGB-D modes measure the scale in
every pass, yet with the same odometry they reach the same values as the monocular mode, and with Basalt odometry all
modes are 2.1--2.2\% off (\cref{app:tables}). The monocular window graph is 2--3\% off indoors and on KITTI but 19\% on
ROVER, and with visual odometry alone, which takes its scale from learned depth, the monocular error increases to 54\%.
For single registrations, measured depth gives the most reliable scale. On the phone of \cref{tab:rgbd}, for example, the
depth-scaled translations are unbiased (median length error of $-0.2\%$), whereas the scale from the stereo pair of the
same rig is biased by $-2.7\%$.

\subsection{Loop closure and map accuracy}
\label{sec:loops}

The same registrations that relocalize \crosstwo{} also close loops when it maps a place, since loop closure uses the
same retrieval, estimator, belief and tests. Until a loop is closed, the map follows the odometry (\cref{sec:backend}),
so we can measure what loop closures contribute by comparing each map with its odometry. Over 104 mapping runs of the
RGB-D, stereo and monocular modes and of \pnp{} on OpenLORIS and ROVER, the 67 runs without a loop edge equal their
odometry to within 0.4\,mm, and all 37 runs with loop edges are more accurate than their odometry.

With the same back end and odometry, the RGB-D mode of \crosstwo{} closes loops in six of the 22 OpenLORIS sequences and
\pnp{} in three. Most of the additional loops are revisits seen from another direction, such as a corridor junction
approached along another arm. The loop edges of \crosstwo{} join views whose headings differ by $87^\circ$ in the
median, compared with $3^\circ$ for \pnp{}. Retrieval offers both estimators the keyframes of the first visit, but at
corridor revisits \vggtx{} verifies 68\% of the offered keyframes that overlap at least 30\% of the current view, and PnP
only 4\%. On corridor1-2, for example, the loop that only \crosstwo{} closes lowers the error of the map from 2.2 to
0.3\,m, whereas the map of \pnp{} retains the error of the odometry. All 48 loop edges that \crosstwo{} keeps outside the
market are correct. In the market, the ground truth is inconsistent by about 3.5\,m over the loop of market1-3, so we
cannot check the loop edges there.

On ROVER, both systems close loops in every session, but the loop edges of \crosstwo{} have half the error (median
0.07\,m compared with 0.14\,m), and its maps are more accurate in seven of the eight sessions (0.095 compared with
0.135\,m; Wilcoxon signed-rank test~\cite{wilcoxon1945}, $p=0.016$). This evidence concerns \crosstwo{} and \pnp{}, which
share their odometry. The gaps to the baselines in \cref{tab:main}, in contrast, mostly reflect their own odometry. On
ROVER, every baseline also closes loops in every session, and on OpenLORIS, the most accurate maps come from
stereo-inertial ORB-SLAM3, which closes loops only in the market.

\subsection{Mapping where feature tracking fails}
\label{sec:tracking}

\begin{figure*}[t]
  \centering
  \figfile{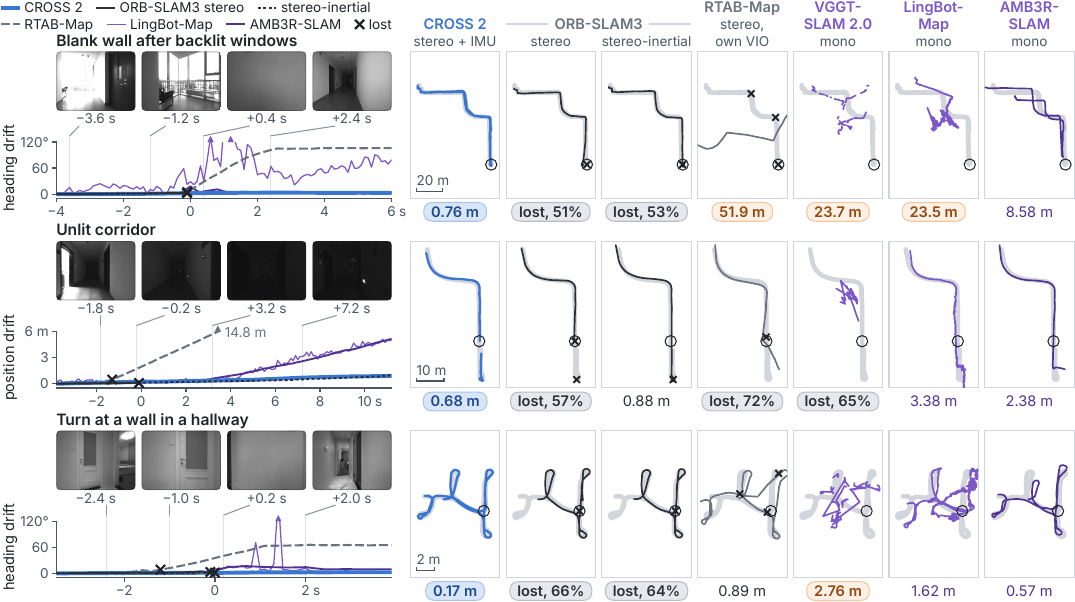}{\textwidth}
  \caption{\textbf{Where the view is almost blank, feature-based odometry loses track, while stereo-inertial \crosstwo{}
  keeps tracking.} Three of the eight places (rings) at which ORB-SLAM3 loses track on OpenLORIS; on the unlit stretch it
  does so only without its IMU. Left: stereo frames with their time from the first lost frame, and the drift of each
  system with per-frame poses from the start of the segment. A cross marks a tracking loss, after which RTAB-Map holds its
  pose and continues. Right: the whole sequence over the ground truth (gray), with the ATE of the sequence or, if it
  failed, the share of frames covered. The map of \crosstwo{} has a gap in the unlit corridor, where it tracks but stores
  no keyframe.}
  \label{fig:tracking}
\end{figure*}

Within a session, robust registration allows a system to continue the same map where feature tracking fails. In our
mapping runs, 11 to 17 of the 30 maps of ORB-SLAM3 with an IMU become fragmented or fail, mostly at tracking failures,
whereas every run of \crosstwo{} ends with one map (\cref{tab:main}). Each fragmented
run of ORB-SLAM3 on OpenLORIS and ROVER contains a tracking loss of at least 1\,s, and in these runs the largest map,
the only part that a later session can relocalize in, holds a median of 33--73\% of the frames. RTAB-Map maintains its
last pose when its visual-inertial odometry fails, so its maps mostly remain connected. However, they deviate by
4.5--5.1\,m on OpenLORIS, compared with 0.6--0.8\,m for \crosstwo{}.

To see what happens at these failures, we examine the places at which ORB-SLAM3 loses track on OpenLORIS
(\cref{fig:tracking}). By the tracking state that it reports per frame, stereo ORB-SLAM3 loses track at eight places,
and its stereo-inertial configuration at six of them. At seven of the eight places, the robot turns in front of a
textureless wall or a door, and the eighth is an unlit stretch of a corridor. All 92 frames of the dataset with at most
13 FAST corners lie at these places, whereas a typical frame contains about 1,200.

The other baselines struggle at the same places. The visual-inertial odometry of RTAB-Map is lost at all eight, and
RTAB-Map then holds its pose for up to 22\,s while the robot turns or drives on. LingBot-Map and AMB3R-SLAM never fragment
their maps, because they return a pose for every frame, but they also retain the erroneous poses where their model fails.
At five of the seven turns, the pose of LingBot-Map jumps by more than $20^\circ$, and AMB3R-SLAM errs by more than
$10^\circ$ at four.

Stereo-inertial \crosstwo{} keeps tracking at all eight places and continues one map, for two different reasons. In the
unlit stretch, \vggtx{} still registers the views: the mode accepts all 40 passes there, and their translations add up
to 14.4\,m where the robot drives 13.7\,m. At the turns, in contrast, the model often fails as well. Of the 17 passes
with a near-blank view, nine report a rotation that disagrees with the gyroscope by $2^\circ$ to $16^\circ$, and the
rotation gate of \cref{sec:imu} rejects them. The IMU then carries the pose alone, for at most 1.5\,s, until a pass is
accepted again, and the drift through the turn stays small. ORB-SLAM3 stereo-inertial also crosses these views on its
IMU, but at each of its six losses it fails to attach to its map again within 5\,s and starts a new one. When tracking
does fail entirely, for example after a sensor outage, \crosstwo{} recovers by relocalizing in the map built so far
(\cref{app:recovery}).

The inertial modes also differ in the accuracy of their maps. On OpenLORIS, stereo \crosstwo{} with an IMU maps as
accurately as with wheel odometry (0.67 compared with 0.82\,m, and 0.26\,m for both without the market). The
monocular-inertial mode keeps tracking at the same places, but in the unlit stretch its scale drifts, and it
overestimates the distance by two thirds. Outdoors at night, the stereo-inertial mode is 5--6\,m off on ROVER, compared
with about 1\,m in the other six sessions, which accounts for most of its ROVER error in \cref{tab:main}. In the night
session with the robot's lamp, ORB-SLAM3 with a stereo camera and RTAB-Map with its visual-inertial odometry are more
accurate (1.3 and 1.1\,m).

\subsection{The real robot experiment}
\label{sec:robot}

\begin{figure*}[t]
  \centering
  \figfile{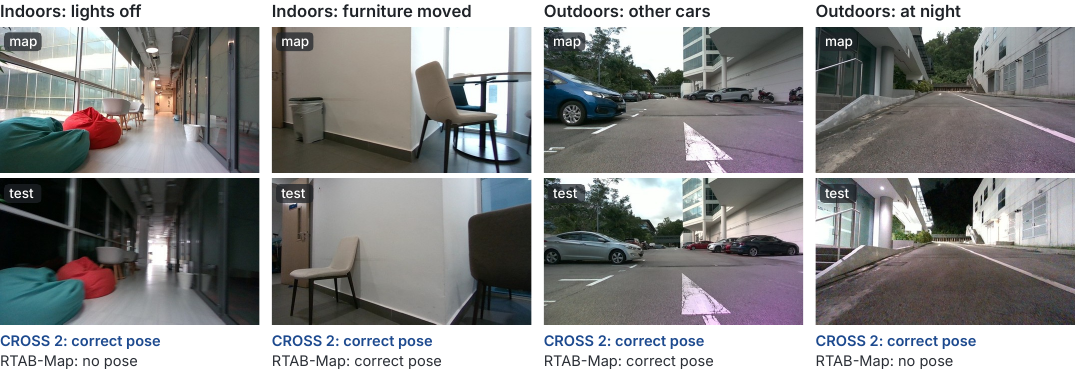}{\textwidth}
  \caption{\textbf{In the real robot experiment, \crosstwo{} relocalizes after the lights, the furniture and the parked
  cars have changed, and at night.} Four of the 216 test sequences: the map frame nearest to the place (top), the last
  frame of the test sequence (bottom) and the outcome, which is the same in the three sensor modes of \crosstwo{} with leg
  odometry and in both setups of RTAB-Map with leg odometry. In these four, RTAB-Map relocalizes where the illumination is
  unchanged.}
  \label{fig:robot}
\end{figure*}

\begin{table*}[t]
  \centering
  \caption{\textbf{The real robot experiment (T3)}: success at the lower threshold (1\,m indoors, 3\,m outdoors) by the
  type of change between map and test, that is, illumination (L), objects (O) or both (LO); all but one of the outdoor L
  and LO trials were recorded at night. Second header row: number of trials. All: success at the lower / upper threshold
  over all trials. $\le$2\,s: fraction of trials with a correct pose within 2\,s; VGGT-SLAM~2.0 and AMB3R-SLAM report their
  poses only after a trial. Wrong: trials that end with a pose beyond the upper threshold. RTAB-Map with an IMU builds its outdoor maps in more than the 2\,h allowed per session, so its
  outdoor trials count as failures without a pose. Best per column in bold.}
  \label{tab:robot}
  \footnotesize
  \setlength{\tabcolsep}{5pt}
  \begin{tabular}{@{}lccccccccc@{}}
    \toprule
    & \multicolumn{3}{c}{indoor trials} & \multicolumn{3}{c}{outdoor trials} & & & \\
    \cmidrule(lr){2-4}\cmidrule(lr){5-7}
    system & L & O & LO & L & O & LO & all & $\le$2\,s & wrong \\
    & 23 & 35 & 31 & 77 & 12 & 29 & 207 & 207 & 207 \\
    \midrule
    \crosstwo{} stereo + leg odom.       & 0.91 & \textbf{1.00} & \textbf{1.00} & 0.96 & \textbf{1.00} & 0.93 & 0.966 / 0.976 & 0.88 & 1 \\
    \crosstwo{} RGB-D + leg odom.        & \textbf{1.00} & \textbf{1.00} & \textbf{1.00} & \textbf{1.00} & \textbf{1.00} & \textbf{0.97} & \textbf{0.995} / \textbf{0.995} & \textbf{0.96} & \textbf{0} \\
    \crosstwo{} mono + leg odom.         & 0.87 & \textbf{1.00} & \textbf{1.00} & 0.99 & \textbf{1.00} & \textbf{0.97} & 0.976 / 0.986 & 0.93 & \textbf{0} \\
    \crosstwo{} stereo + IMU             & \textbf{1.00} & \textbf{1.00} & 0.97 & 0.94 & \textbf{1.00} & 0.93 & 0.961 / 0.961 & 0.88 & 4 \\
    \crosstwo{} mono + IMU               & 0.91 & \textbf{1.00} & 0.97 & 0.95 & \textbf{1.00} & 0.93 & 0.957 / 0.971 & 0.78 & 2 \\
    \midrule
    \pnp{} RGB-D + leg odom.             & 0.91 & 0.91 & \textbf{1.00} & 0.84 & \textbf{1.00} & 0.69 & 0.874 / 0.874 & 0.68 & 1 \\
    CROSS~\cite{cross1} RGB-D + leg odom. & 0.17 & 0.06 & 0.03 & 0.01 & 0.17 & 0.03 & 0.053 / 0.106 & 0.09 & 104 \\
    \midrule
    RTAB-Map RGB-D + leg odom.           & 0.39 & 0.34 & 0.23 & 0.00 & 0.58 & 0.03 & 0.174 / 0.174 & 0.09 & \textbf{0} \\
    RTAB-Map stereo + leg odom.          & 0.30 & 0.34 & 0.23 & 0.00 & 0.67 & 0.03 & 0.169 / 0.169 & 0.11 & \textbf{0} \\
    RTAB-Map stereo + IMU                & 0.22 & 0.17 & 0.16 & 0.00 & 0.00 & 0.00 & 0.077 / 0.087 & 0.06 & 1 \\
    RTAB-Map RGB-D + IMU                 & 0.13 & 0.29 & 0.16 & 0.00 & 0.00 & 0.00 & 0.087 / 0.101 & 0.06 & 2 \\
    \midrule
    ORB-SLAM3 stereo                     & 0.17 & 0.14 & 0.00 & 0.00 & 0.08 & 0.00 & 0.048 / 0.048 & 0.02 & \textbf{0} \\
    ORB-SLAM3 RGB-D                      & 0.13 & 0.03 & 0.00 & 0.00 & 0.17 & 0.00 & 0.029 / 0.029 & 0.02 & \textbf{0} \\
    ORB-SLAM3 stereo + IMU               & 0.13 & 0.40 & 0.13 & 0.05 & 0.92 & 0.03 & 0.179 / 0.184 & 0.00 & 2 \\
    ORB-SLAM3 RGB-D + IMU                & 0.26 & 0.29 & 0.10 & 0.03 & 0.92 & 0.03 & 0.159 / 0.159 & 0.00 & \textbf{0} \\
    \midrule
    VGGT-SLAM 2.0 mono                   & 0.74 & 0.86 & 0.65 & 0.51 & 0.50 & 0.21 & 0.570 / 0.575 & -- & \textbf{0} \\
    LingBot-Map mono                     & 0.00 & 0.14 & 0.13 & 0.01 & 0.08 & 0.00 & 0.053 / 0.077 & 0.09 & 191 \\
    AMB3R-SLAM mono                      & 0.22 & 0.29 & 0.16 & 0.03 & 0.83 & 0.00 & 0.155 / 0.155 & -- & \textbf{0} \\
    \bottomrule
  \end{tabular}
\end{table*}

To evaluate \crosstwo{} on a platform of our own, we recorded data with a Lite3 quadruped that carries a RealSense D455
and a ZED~2i stereo camera. The leg odometry of the robot serves as the odometry, and its body IMU (196\,Hz) as the IMU of
the inertial modes. We first mapped an office floor along a trajectory of about 550\,m and, in daylight, a campus route of
about 990\,m. We then traversed both routes again in five recordings. Indoors, the illumination or the furniture had
changed since the mapping session, and outdoors we recorded in daylight, with different parked cars, and at night.

From these recordings, we extracted 216 test sequences of 10\,s at places where the scene had changed (\cref{fig:robot}),
and we use each sequence as one T3 trial. Because the test traversals follow the mapped routes in the same direction,
the viewpoints remain similar to those of the map, and the experiment isolates changes in appearance. \crosstwo{} runs in
its default setting on both routes, without the outdoor setting of KITTI and ROVER. Since the robot provides no ground
truth, we compute reference poses offline with RoMa~\cite{edstedt2024roma}, a dense matcher that the evaluated systems do
not use, together with the measured depth of the D455 and pose graphs over the leg odometry (\cref{app:robot}). On three
OpenLORIS scenes with motion capture, this procedure places 90\% of the reference poses within about 0.3\,m of the ground
truth. On the robot data, 207 of the 216 sequences obtain a reference, and we evaluate these.

\Cref{tab:robot} summarizes the results. Each sensor mode of \crosstwo{} relocalizes in 96--99.5\% of the 207 trials,
compared with 87\% for \pnp{}, 57\% for VGGT-SLAM~2.0 and at most 18\% for the other baselines. As on ROVER, the
difference is largest at night: of the 105 night trials, \crosstwo{} fails in at most 7 and \pnp{} in 21, while ORB-SLAM3
succeeds in at most 4. When only objects have changed, in contrast, \pnp{} performs almost as well as \crosstwo{}. With
leg odometry, \crosstwo{} also relocalizes early, with its first correct pose available after a median of 0.5--0.6\,s.

The feature-based baselines fail for different reasons. RTAB-Map with the leg odometry retrieved candidates in nearly
all of its failed trials and rejected them because too few features matched, as in \cref{sec:registration}. When we let
RTAB-Map with its visual-inertial odometry finish its outdoor maps beyond the time limit, it relocalizes in 10--11 of
the 13 outdoor day trials but in at most 3 of the 105 night trials. Since its odometry never loses track there, these
night failures are failed place recognition. ORB-SLAM3 without an IMU breaks its maps of the two routes into 6 to 11
parts where it loses track, so that about half of the test places lie outside the largest part, which a query has to
join. With an IMU, ORB-SLAM3 keeps each route in one map, yet it relocalizes in only 16--18\% of the trials and in at most
4 of the 105 night trials.

Among the learned systems, VGGT-SLAM~2.0 returns no pose in 88 trials, but every final pose that it returns lies within the
upper threshold. In most of these 88 trials, it accepts no loop closure between the trial and the map, and in the others,
its last keyframe is more than 2\,s old when the trial ends, too old to count as its final pose. LingBot-Map, in contrast, drifts over the long mapping sessions, so 191 of its 207 final poses are
wrong.

We examined the 13 failed trials of the three modes of \crosstwo{} with leg odometry and found three causes. In eight
trials, the system returns no pose. For example, a car park that is full in the map and empty at night fails in all modes
and for all baselines. In two trials of the stereo mode, the poses are 4.4 and 7.5\,m off, in a covered walkway with
repeating wall panels, which is a perceptually aliased place in the sense of \cref{sec:limits}. In the remaining three
trials, the pose agrees with one pass of the map to within 0.11\,m, but the map contains a second pass of the same place
that is displaced by more than 1\,m, and the benchmark compares the pose with the nearer keyframe.

\textit{Places outside the map.} On the test sequences, \crosstwo{} with leg odometry rarely returns a pose that is far
from the true one: 612 of its 613 final poses lie within the upper threshold. All of these places are contained in the
map, however. To measure how often the system returns a pose for a place outside the map, we relocalized the indoor
sequences in the outdoor map and the outdoor sequences in the indoor map, so that any returned pose is false. \pnp{},
RTAB-Map, ORB-SLAM3 and VGGT-SLAM~2.0 return no pose in these trials, whereas the three modes of \crosstwo{} return one in
2 or 3 of the 126 trials in the indoor map and in at most 1 of the 90 trials in the outdoor map.

In each of these 8 poses, the map frame shows a different place from the query. In five, it resembles the query in type,
such as the covered walkway at night registered to an office corridor, and the other three register a car park to an
office. Most of these poses appear late, five of the eight after more than 4\,s, whereas 90\% of the correct poses on the
test sequences arrive within the first second. With the outdoor setting of KITTI and ROVER, which accepts references at a
lower covisibility and clusters proposals over a larger radius, \crosstwo{} relocalizes in no more of the outdoor test
trials, but it returns a pose for up to 26\% of the indoor sequences placed in the outdoor map.

\subsection{Ablations}
\label{sec:ablations}

\begin{table}[t]
  \centering
  \caption{\textbf{Fine-tuning.} Released \vggto{} against \vggtx{} in the same system configuration, with geometric
  covisibility in both arms: T3 success at the lower threshold, with the trials won / lost by the fine-tuned model.
  Bottom: offline pose accuracy on held-out pairs (AUC at $3^\circ$; ROVER cross-session pairs at $30^\circ$).}
  \label{tab:finetune}
  \footnotesize
  \setlength{\tabcolsep}{2.5pt}
  \begin{tabular}{@{}lcc@{}}
    \toprule
    system & OpenLORIS RS@1\,m & ROVER RS@3\,m \\
    \midrule
    stereo          & 0.81\,$\to$\,0.81 (+3/$-$3)  & 0.88\,$\to$\,\textbf{0.94} (+80/$-$19) \\
    mono + odometry & 0.73\,$\to$\,0.73 (+5/$-$5)  & 0.91\,$\to$\,\textbf{0.97} (+65/$-$7) \\
    mono + IMU      & 0.65\,$\to$\,0.68 (+13/$-$6) & 0.81\,$\to$\,0.82 (+99/$-$83) \\
    \midrule
    \multicolumn{3}{@{}l@{}}{offline AUC: ETH3D 0.721\,$\to$\,0.724, DTU 0.885\,$\to$\,0.921,} \\
    \multicolumn{3}{@{}l@{}}{OpenLORIS cross-session 0.117\,$\to$\,0.173,} \\
    \multicolumn{3}{@{}l@{}}{ROVER cross-session 0.333\,$\to$\,0.439} \\
    \bottomrule
  \end{tabular}
\end{table}

\textit{Fine-tuning.} In \cref{tab:finetune}, we isolate the effect of the fine-tuned backbone by running the same
configuration with both models. Fine-tuning improves relocalization on ROVER in all configurations, most for stereo (80
trials won and 19 lost) and for monocular with odometry (65 won and 7 lost), and it is neutral on OpenLORIS. With an IMU,
the effect on ROVER is within the run-to-run variation at 3\,m and significant at 5\,m (96 trials won and 57 lost).
Offline, the gain appears in cross-session pairs, while single-session accuracy on ETH3D and DTU~\cite{aanaes2016dtu} is
preserved or improved. In contrast, fine-tuning all weights without the measures of \cref{sec:finetune} lowered
single-session pose accuracy on ETH3D from 0.72 to 0.51 AUC@3$^\circ$. The only systematic loss occurs in the OpenLORIS
corridor, where the fine-tuned model accepts more long loop edges between the end and the start of the corridor loop,
with larger errors (\cref{sec:limits}).

\textit{Covisibility.} In an offline probe with an earlier checkpoint, the head ranked overlapping pairs better than the
geometric score (AUC of 0.988 compared with 0.974 on OpenLORIS windows). In the system, replacing the geometric score by
the calibrated head improved stereo relocalization on ROVER, with 44 trials won and 19 lost, and left OpenLORIS and
SimChange unchanged. The calibration is essential: without it, the head lost about one in eight ROVER trials, because its
probabilities are compressed outdoors and fewer references pass the gate. Across six covisibility variants on ROVER,
relocalization success followed the number of references that passed the gate in each pass, not the offline ranking
quality. The head also removes the need for the depth head of the keyframes, which raised the throughput of our benchmark
runs by 5--35\%.

\begin{table}[t]
  \centering
  \caption{\textbf{Design choices.} Each row is a controlled comparison made when the component was introduced (same code
  and data, one change). Rows come from different code versions, so values are comparable only within a row.}
  \label{tab:ablations}
  \footnotesize
  \setlength{\tabcolsep}{2.5pt}
  \begin{tabular}{@{}p{2.35cm}p{3.05cm}c@{}}
    \toprule
    component & measurement & without $\to$ with \\
    \midrule
    mapping back end & ROVER T1, stereo / PnP (m) & 0.64 / 1.58 $\to$ \textbf{0.09} / \textbf{0.13} \\
    verified loop closure (PnP) & RS within 1\,m, $5^\circ$; two rendered scenes & 0.48 / 0.33 $\to$ \textbf{0.53} / \textbf{0.48} \\
    rotation test & aliased corridor loops kept; true KITTI loops kept & 52 $\to$ \textbf{1}; 2,199 $\to$ 2,199 \\
    placement rule (stereo) & wrong T3 poses, ROVER / OpenLORIS & 22 / 43 $\to$ \textbf{12} / \textbf{27} \\
    six keyframes (vs four) & OpenLORIS T2 LR@1\,m & 0.54 $\to$ \textbf{0.66} \\
    map-anchor filter (mono) & indoor validation T2 LR@1\,m & 0.85 $\to$ \textbf{0.93} \\
    learned-depth prior (IMU) & front-end ATE / DPVO + IMU & 0.89$\times$ $\to$ \textbf{0.58}$\times$ \\
    depth-bias state (IMU) & front-end ATE, ROVER segment (m) & 11.7 $\to$ \textbf{1.35} \\
    IMU translation gate & KITTI 01 map ATE, mono + IMU (m) & 158 $\to$ \textbf{38} \\
    odometry scale guard & ROVER night T1, stereo + Basalt (m) & 38.9 $\to$ \textbf{1.9} \\
    calibrated covis.\ head & ROVER T3, stereo, trials won / lost & +44 / $-$19 \\
    \bottomrule
  \end{tabular}
\end{table}

\textit{Back end, scale and pass size.} \Cref{tab:ablations} summarizes the other design choices that changed the
results, each of which addresses a specific failure. The largest effect on mapping came from the mapping back end, that
is, the rules for mapping sessions together with the other changes of \cref{sec:backend}. With the same odometry, the
ROVER maps became 7 times more accurate with the stereo estimator and 12 times more accurate with PnP. The placement rule
reduced the wrong relocalizations of stereo \crosstwo{} from 22 to 12 on ROVER and from 43 to 27 on OpenLORIS, at the cost
of 4 and 5 correct trials. With only four keyframes per pass, recall dropped for each OpenLORIS corridor query, whereas
adding the right images of two keyframes to a pass of six keyframes did not change relocalization. The odometry scale
guard was triggered in 907 benchmark runs only on the night sequence for which it was designed.

\subsection{Runtime}
\label{sec:runtime}

\begin{table}[t]
  \centering
  \caption{\textbf{On one RTX 5090, \crosstwo{} localizes at 15 to 40 frames per second in every sensor mode.} Frames per
  second while localizing a query session (OpenLORIS office1-2 in the map of office1-1) and while mapping (map). Pass: mean
  time of one \vggtx{} pass (PnP for \pnp{}). Observation: mean / 95th-percentile time of a frame that runs a pass, about a
  third of the frames (every frame for \pnp{}); the other frames take 3\,ms (8\,ms with an IMU). Fast: 416\,px images, and
  four keyframes per pass in the stereo modes.}
  \label{tab:runtime}
  \footnotesize
  \setlength{\tabcolsep}{4pt}
  \begin{tabular}{@{}lccccc@{}}
    \toprule
    & \multicolumn{2}{c}{query FPS} & map & pass & observation \\
    \cmidrule(lr){2-3}
    mode & default & fast & FPS & (ms) & (ms) \\
    \midrule
    \pnp{} RGB-D + wheel       & 41.4 & --   & 33.7 & 11  & 24 / 29 \\
    \crosstwo{} RGB-D + wheel  & 38.9 & 45.6 & 36.6 & 54  & 67 / 71 \\
    \crosstwo{} mono + wheel   & 39.5 & 46.0 & 42.6 & 52  & 66 / 70 \\
    \crosstwo{} stereo + wheel & 25.4 & 37.7 & 34.9 & 75  & 93 / 104 \\
    \crosstwo{} mono + IMU     & 19.3 & 21.4 & 17.5 & 65  & 130 / 134 \\
    \crosstwo{} stereo + IMU   & 14.9 & 20.5 & 17.4 & 108 & 163 / 168 \\
    \bottomrule
  \end{tabular}
\end{table}

\Cref{tab:runtime} reports the throughput on one RTX 5090. Because observations are gated by motion, a pass runs on about
a third of the frames, and over a whole query session every mode processes frames faster than a 10\,Hz camera delivers
them. The stereo-inertial mode has the smallest margin, with 15 frames per second. Within the 10\,s relocalization
trials, the rates are lower, from 9.5 frames per second in the stereo-inertial mode to 35.5 in the monocular mode, likely
because each trial starts with empty caches and observes every frame at first.

The pass dominates the processing time, with 76\% in the stereo mode, and in the inertial modes most of the remaining
time goes to the measurements of the window graph on the same frames. Retrieval takes about 2\,ms and PGO a few
milliseconds. A \vggtx{} pass is five to seven times slower than PnP, yet with wheel odometry the monocular and RGB-D
modes process nearly as many frames per second as \pnp{}, which runs PnP on every frame. On this GPU, the fast settings
raise the frame rate by only 1.1 to 1.5 times, while in our tests they lost 1--6\% of the relocalized trials in the
stereo and monocular modes and 21\% of those on ROVER in the stereo-inertial mode. We therefore keep 512\,px images and six
keyframes by default.

\subsection{Failure modes and limitations}
\label{sec:limits}

\textit{Perceptually aliased places.} We find that about half of the failures of \crosstwo{} with a stereo or RGB-D
camera occur in two OpenLORIS scenes, the corridor and the market, which account for a tenth of the trials. The corridor
contains perceptually aliased segments, and a query can be registered to the wrong one: all but one of the OpenLORIS
poses with errors above 10\,m lie there. In the cases we inspected, the query joins a segment with the same appearance
and viewing direction as the true one. The wrong segment likely remains consistent with the robot's motion, and the
in-pass test cannot detect it when all keyframes of a pass come from it. In the same corridor, the fine-tuned model also
accepts more long loop edges, and their larger errors likely bend the map.

In the market, by comparison, most failures are near misses with final errors of 1--2\,m, and on ROVER most failures
occur under severe appearance changes at night or across seasons, over a third of them without a pose. A variant of the
rendered corridor that is nearly symmetric under a rotation of $180^\circ$ shows the weakness of the corridor in
isolation. Once most of the furniture had changed, half of the map matches of \vggtx{} pointed to wrong places, the
placement rule withheld the merge, and stereo \crosstwo{} returned no pose in 6 of 11 trials that PnP solved correctly.
The same weakness appears when the true place is missing from the map, where \crosstwo{} returns a pose in 0--2\% of the
robot trials with the default setting (\cref{sec:robot}). Rejecting confident registrations to perceptually aliased
places will likely require reasoning over several passes or over the structure of the map.

\textit{Sensors.} A monocular camera cannot detect an odometry fault with a wrong scale, so the scale guard does not
apply to it. The guard reacts to a change of this scale, and a constant bias passes it in every mode: the leg odometry of
the quadruped reads 9--15\% short of the two depth cameras, and all maps built with it have the scale of the odometry.
The inertial window graph needs motion to observe the scale and drifts more than Basalt outdoors. The results of
monocular \crosstwo{} with an IMU also depend on the GPU host: on ROVER, identical runs reach 0.79 or 0.91 relocalization
success at 5\,m, for a reason we have not found.

\textit{Evaluation.} We report all results from single runs. The stereo, RGB-D and odometry configurations are nearly
deterministic, whereas the configurations with visual or inertial odometry vary between runs. Because the external
odometry of ROVER and SimChange is simulated from ground truth, the ROVER mapping results with this odometry measure the
back end, not a deployed odometry. Finally, a hypothesis is realized only at a new keyframe, so a robot that stands still
can relocalize only after it moves.

%======================================================================================================================
\section{Conclusion}
\label{sec:conclusion}

We presented \crosstwo{}, a multi-session mapping system with relocalization robust to environmental change. It registers
the current view to retrieved keyframes with \vggtx{}, recovers the metric scale of each registration from onboard
measurements, and accepts a registration only after temporal and statistical verification. The model registers views
where local features stop matching, and the verification rejects most of its confident errors, which in our experiments no
threshold on a single registration separated from correct ones. With odometry, \crosstwo{} relocalizes in 95--96\% of the
ROVER trials across seasons and at night and in 96--99.5\% of the trials of the real robot experiment, more precisely than feature-based systems. The same
registrations close loops seen from other directions, and every mapping run ends with one map. Two directions remain open:
rejecting the remaining confident registrations in perceptually aliased environments, in particular when the true place is
not in the map, and reducing the computational requirements for onboard deployment.

\bibliographystyle{plainnat}
\bibliography{references}

\begin{thebibliography}{81}
\providecommand{\natexlab}[1]{#1}
\providecommand{\url}[1]{\texttt{#1}}
\expandafter\ifx\csname urlstyle\endcsname\relax
  \providecommand{\doi}[1]{doi: #1}\else
  \providecommand{\doi}{doi: \begingroup \urlstyle{rm}\Url}\fi

\bibitem[Aan{\ae}s et~al.(2016)Aan{\ae}s, Jensen, Vogiatzis, Tola, and
  Dahl]{aanaes2016dtu}
Henrik Aan{\ae}s, Rasmus~Ramsb{\o}l Jensen, George Vogiatzis, Engin Tola, and
  Anders~Bjorholm Dahl.
\newblock Large-scale data for multiple-view stereopsis.
\newblock \emph{International Journal of Computer Vision}, 120\penalty0
  (2):\penalty0 153--168, 2016.
\newblock \doi{10.1007/s11263-016-0902-9}.

\bibitem[Ali-bey et~al.(2024)Ali-bey, Chaib-draa, and Gigu{\`e}re]{ali2024boq}
Amar Ali-bey, Brahim Chaib-draa, and Philippe Gigu{\`e}re.
\newblock {BoQ}: A place is worth a bag of learnable queries.
\newblock In \emph{Proceedings of the IEEE/CVF Conference on Computer Vision
  and Pattern Recognition (CVPR)}, pages 17794--17803, 2024.
\newblock \doi{10.1109/CVPR52733.2024.01685}.

\bibitem[Arandjelovi{\'c} et~al.(2016)Arandjelovi{\'c}, Gronat, Torii, Pajdla,
  and Sivic]{arandjelovic2016netvlad}
Relja Arandjelovi{\'c}, Petr Gronat, Akihiko Torii, Tomas Pajdla, and Josef
  Sivic.
\newblock {NetVLAD}: {CNN} architecture for weakly supervised place
  recognition.
\newblock In \emph{Proceedings of the IEEE Conference on Computer Vision and
  Pattern Recognition (CVPR)}, pages 5297--5307, 2016.
\newblock \doi{10.1109/CVPR.2016.572}.

\bibitem[Arnold et~al.(2022)Arnold, Wynn, Vicente, Garcia-Hernando, Monszpart,
  Prisacariu, Turmukhambetov, and Brachmann]{arnold2022mapfree}
Eduardo Arnold, Jamie Wynn, Sara Vicente, Guillermo Garcia-Hernando, {\'A}ron
  Monszpart, Victor Prisacariu, Daniyar Turmukhambetov, and Eric Brachmann.
\newblock Map-free visual relocalization: Metric pose relative to a single
  image.
\newblock In \emph{Proceedings of the European Conference on Computer Vision
  (ECCV)}, Lecture Notes in Computer Science, pages 690--708. Springer, 2022.
\newblock \doi{10.1007/978-3-031-19769-7_40}.

\bibitem[Berton and Masone(2025)]{berton2025megaloc}
Gabriele Berton and Carlo Masone.
\newblock {MegaLoc}: One retrieval to place them all.
\newblock In \emph{Proceedings of the IEEE/CVF Conference on Computer Vision
  and Pattern Recognition Workshops (CVPRW)}, pages 2852--2858, 2025.
\newblock \doi{10.1109/CVPRW67362.2025.00269}.

\bibitem[Cabon et~al.(2020)Cabon, Murray, and Humenberger]{cabon2020vkitti2}
Yohann Cabon, Naila Murray, and Martin Humenberger.
\newblock Virtual {KITTI} 2, 2020.
\newblock arXiv preprint arXiv:2001.10773.

\bibitem[Cadena et~al.(2016)Cadena, Carlone, Carrillo, Latif, Scaramuzza,
  Neira, Reid, and Leonard]{cadena2016past}
Cesar Cadena, Luca Carlone, Henry Carrillo, Yasir Latif, Davide Scaramuzza,
  Jos{\'e} Neira, Ian Reid, and John~J. Leonard.
\newblock Past, present, and future of simultaneous localization and mapping:
  Toward the robust-perception age.
\newblock \emph{IEEE Transactions on Robotics}, 32\penalty0 (6):\penalty0
  1309--1332, 2016.
\newblock \doi{10.1109/TRO.2016.2624754}.

\bibitem[Cai et~al.(2023)Cai, Tung, Wang, Averbuch-Elor, Hariharan, and
  Snavely]{cai2023doppelgangers}
Ruojin Cai, Joseph Tung, Qianqian Wang, Hadar Averbuch-Elor, Bharath Hariharan,
  and Noah Snavely.
\newblock Doppelgangers: Learning to disambiguate images of similar structures.
\newblock In \emph{Proceedings of the IEEE/CVF International Conference on
  Computer Vision (ICCV)}, pages 34--44, 2023.
\newblock \doi{10.1109/ICCV51070.2023.00010}.

\bibitem[Campos et~al.(2021)Campos, Elvira, G{\'o}mez~Rodr{\'\i}guez, Montiel,
  and Tard{\'o}s]{campos2021orb}
Carlos Campos, Richard Elvira, Juan~J. G{\'o}mez~Rodr{\'\i}guez, Jos{\'e} M.~M.
  Montiel, and Juan~D. Tard{\'o}s.
\newblock {ORB-SLAM3}: An accurate open-source library for visual,
  visual--inertial, and multimap {SLAM}.
\newblock \emph{IEEE Transactions on Robotics}, 37\penalty0 (6):\penalty0
  1874--1890, 2021.
\newblock \doi{10.1109/TRO.2021.3075644}.

\bibitem[Chen et~al.(2026)Chen, Gao, Zhang, Chen, Xue, Wang, Rupprecht, Cao,
  Zhu, Shen, Yao, and Xu]{chen2026lingbotmap}
Lin-Zhuo Chen, Jian Gao, Shangzhan Zhang, Yihang Chen, Nan Xue, Jianyuan Wang,
  Christian Rupprecht, Xun Cao, Xing Zhu, Yujun Shen, Yao Yao, and Yinghao Xu.
\newblock Geometric context transformer for streaming {3D} reconstruction.
\newblock In \emph{Proceedings of the European Conference on Computer Vision
  (ECCV)}, Lecture Notes in Computer Science, pages 293--314. Springer, 2026.
\newblock \doi{10.1007/978-3-032-37467-7_17}.

\bibitem[Churchill and Newman(2013)]{churchill2013experience}
Winston Churchill and Paul Newman.
\newblock Experience-based navigation for long-term localisation.
\newblock \emph{The International Journal of Robotics Research}, 32\penalty0
  (14):\penalty0 1645--1661, 2013.
\newblock \doi{10.1177/0278364913499193}.

\bibitem[Cramariuc et~al.(2023)Cramariuc, Bernreiter, Tschopp, Fehr, Reijgwart,
  Nieto, Siegwart, and Cadena]{cramariuc2023maplab2}
Andrei Cramariuc, Lukas Bernreiter, Florian Tschopp, Marius Fehr, Victor
  Reijgwart, Juan Nieto, Roland Siegwart, and Cesar Cadena.
\newblock {maplab 2.0} -- a modular and multi-modal mapping framework.
\newblock \emph{IEEE Robotics and Automation Letters}, 8\penalty0 (2):\penalty0
  520--527, 2023.
\newblock \doi{10.1109/LRA.2022.3227865}.

\bibitem[Cummins and Newman(2011)]{cummins2008fabmap2}
Mark Cummins and Paul Newman.
\newblock Appearance-only {SLAM} at large scale with {FAB-MAP} 2.0.
\newblock \emph{The International Journal of Robotics Research}, 30\penalty0
  (9):\penalty0 1100--1123, 2011.
\newblock \doi{10.1177/0278364910385483}.

\bibitem[Deng et~al.(2026)Deng, Ti, Xu, Yang, and Xie]{vggtlong}
Kai Deng, Zexin Ti, Jiawei Xu, Jian Yang, and Jin Xie.
\newblock {VGGT-Long}: Chunk it, loop it, align it -- pushing {VGGT}'s limits
  on kilometer-scale long {RGB} sequences.
\newblock In \emph{Proceedings of the IEEE International Conference on Robotics
  and Automation (ICRA)}, pages 5446--5453, 2026.
\newblock \doi{10.1109/ICRA57385.2026.11697137}.

\bibitem[DeTone et~al.(2018)DeTone, Malisiewicz, and
  Rabinovich]{detone2018superpoint}
Daniel DeTone, Tomasz Malisiewicz, and Andrew Rabinovich.
\newblock {SuperPoint}: Self-supervised interest point detection and
  description.
\newblock In \emph{Proceedings of the IEEE/CVF Conference on Computer Vision
  and Pattern Recognition Workshops (CVPRW)}, 2018.
\newblock \doi{10.1109/CVPRW.2018.00060}.

\bibitem[Dong et~al.(2025)Dong, Wang, Liu, Cai, Fan, Kannala, and
  Yang]{dong2025reloc3r}
Siyan Dong, Shuzhe Wang, Shaohui Liu, Lulu Cai, Qingnan Fan, Juho Kannala, and
  Yanchao Yang.
\newblock {Reloc3r}: Large-scale training of relative camera pose regression
  for generalizable, fast, and accurate visual localization.
\newblock In \emph{Proceedings of the IEEE/CVF Conference on Computer Vision
  and Pattern Recognition (CVPR)}, pages 16739--16752, 2025.
\newblock \doi{10.1109/CVPR52734.2025.01560}.

\bibitem[Edstedt et~al.(2024)Edstedt, Sun, B{\"o}kman, Wadenb{\"a}ck, and
  Felsberg]{edstedt2024roma}
Johan Edstedt, Qiyu Sun, Georg B{\"o}kman, M{\aa}rten Wadenb{\"a}ck, and
  Michael Felsberg.
\newblock {RoMa}: Robust dense feature matching.
\newblock In \emph{Proceedings of the IEEE/CVF Conference on Computer Vision
  and Pattern Recognition (CVPR)}, pages 19790--19800, 2024.
\newblock \doi{10.1109/CVPR52733.2024.01871}.

\bibitem[Elvira et~al.(2019)Elvira, Tard{\'o}s, and Montiel]{elvira2019atlas}
Richard Elvira, Juan~D. Tard{\'o}s, and Jos{\'e} M.~M. Montiel.
\newblock {ORBSLAM-Atlas}: A robust and accurate multi-map system.
\newblock In \emph{Proceedings of the IEEE/RSJ International Conference on
  Intelligent Robots and Systems (IROS)}, pages 6253--6259, 2019.
\newblock \doi{10.1109/IROS40897.2019.8967572}.

\bibitem[Fischler and Bolles(1981)]{fischler1981ransac}
Martin~A. Fischler and Robert~C. Bolles.
\newblock Random sample consensus: A paradigm for model fitting with
  applications to image analysis and automated cartography.
\newblock \emph{Communications of the ACM}, 24\penalty0 (6):\penalty0 381--395,
  1981.
\newblock \doi{10.1145/358669.358692}.

\bibitem[Forster et~al.(2017)Forster, Carlone, Dellaert, and
  Scaramuzza]{forster2017preintegration}
Christian Forster, Luca Carlone, Frank Dellaert, and Davide Scaramuzza.
\newblock On-manifold preintegration for real-time visual--inertial odometry.
\newblock \emph{IEEE Transactions on Robotics}, 33\penalty0 (1):\penalty0
  1--21, 2017.
\newblock \doi{10.1109/TRO.2016.2597321}.

\bibitem[G{\'a}lvez-L{\'o}pez and Tard{\'o}s(2012)]{galvezlopez2012dbow}
Dorian G{\'a}lvez-L{\'o}pez and Juan~D. Tard{\'o}s.
\newblock Bags of binary words for fast place recognition in image sequences.
\newblock \emph{IEEE Transactions on Robotics}, 28\penalty0 (5):\penalty0
  1188--1197, 2012.
\newblock \doi{10.1109/TRO.2012.2197158}.

\bibitem[Geiger et~al.(2012)Geiger, Lenz, and Urtasun]{geiger2012kitti}
Andreas Geiger, Philip Lenz, and Raquel Urtasun.
\newblock Are we ready for autonomous driving? {The} {KITTI} vision benchmark
  suite.
\newblock In \emph{Proceedings of the IEEE Conference on Computer Vision and
  Pattern Recognition (CVPR)}, pages 3354--3361, 2012.
\newblock \doi{10.1109/CVPR.2012.6248074}.

\bibitem[Hirschm{\"u}ller(2008)]{hirschmuller2008sgbm}
Heiko Hirschm{\"u}ller.
\newblock Stereo processing by semiglobal matching and mutual information.
\newblock \emph{IEEE Transactions on Pattern Analysis and Machine
  Intelligence}, 30\penalty0 (2):\penalty0 328--341, 2008.
\newblock \doi{10.1109/TPAMI.2007.1166}.

\bibitem[Huber(1964)]{huber1964robust}
Peter~J. Huber.
\newblock Robust estimation of a location parameter.
\newblock \emph{The Annals of Mathematical Statistics}, 35\penalty0
  (1):\penalty0 73--101, 1964.
\newblock \doi{10.1214/aoms/1177703732}.

\bibitem[Karaev et~al.(2023)Karaev, Rocco, Graham, Neverova, Vedaldi, and
  Rupprecht]{dynamicreplica}
Nikita Karaev, Ignacio Rocco, Benjamin Graham, Natalia Neverova, Andrea
  Vedaldi, and Christian Rupprecht.
\newblock {DynamicStereo}: Consistent dynamic depth from stereo videos.
\newblock In \emph{Proceedings of the IEEE/CVF Conference on Computer Vision
  and Pattern Recognition (CVPR)}, pages 13229--13239, 2023.
\newblock \doi{10.1109/CVPR52729.2023.01271}.

\bibitem[Keetha et~al.(2026)Keetha, M{\"u}ller, Sch{\"o}nberger, Porzi, Zhang,
  Fischer, Knapitsch, Zauss, Weber, Antunes, Luiten, Lopez-Antequera,
  Rota~Bul{\`o}, Richardt, Ramanan, Scherer, and
  Kontschieder]{keetha2025mapanything}
Nikhil Keetha, Norman M{\"u}ller, Johannes Sch{\"o}nberger, Lorenzo Porzi,
  Yuchen Zhang, Tobias Fischer, Arno Knapitsch, Duncan Zauss, Ethan Weber,
  Nelson Antunes, Jonathon Luiten, Manuel Lopez-Antequera, Samuel
  Rota~Bul{\`o}, Christian Richardt, Deva Ramanan, Sebastian Scherer, and Peter
  Kontschieder.
\newblock {MapAnything}: Universal feed-forward metric {3D} reconstruction.
\newblock In \emph{Proceedings of the International Conference on 3D Vision
  (3DV)}, pages 499--509, 2026.
\newblock \doi{10.1109/3DV69130.2026.00054}.

\bibitem[Khanna et~al.(2024)Khanna, Mao, Jiang, Haresh, Shacklett, Batra,
  Clegg, Undersander, Chang, and Savva]{khanna2023hssd}
Mukul Khanna, Yongsen Mao, Hanxiao Jiang, Sanjay Haresh, Brennan Shacklett,
  Dhruv Batra, Alexander Clegg, Eric Undersander, Angel~X. Chang, and Manolis
  Savva.
\newblock Habitat synthetic scenes dataset ({HSSD-200}): An analysis of {3D}
  scene scale and realism tradeoffs for {ObjectGoal} navigation.
\newblock In \emph{Proceedings of the IEEE/CVF Conference on Computer Vision
  and Pattern Recognition (CVPR)}, pages 16384--16393, 2024.
\newblock \doi{10.1109/CVPR52733.2024.01550}.

\bibitem[Kim et~al.(2010)Kim, Kaess, Fletcher, Leonard, Bachrach, Roy, and
  Teller]{kim2010anchor}
Been Kim, Michael Kaess, Luke Fletcher, John Leonard, Abraham Bachrach,
  Nicholas Roy, and Seth Teller.
\newblock Multiple relative pose graphs for robust cooperative mapping.
\newblock In \emph{Proceedings of the IEEE International Conference on Robotics
  and Automation (ICRA)}, pages 3185--3192, 2010.
\newblock \doi{10.1109/ROBOT.2010.5509154}.

\bibitem[Labb{\'e} and Michaud(2018)]{labbe2018multisession}
Mathieu Labb{\'e} and Fran{\c{c}}ois Michaud.
\newblock Long-term online multi-session graph-based {SPLAM} with memory
  management.
\newblock \emph{Autonomous Robots}, 42\penalty0 (6):\penalty0 1133--1150, 2018.
\newblock \doi{10.1007/s10514-017-9682-5}.

\bibitem[Labb{\'e} and Michaud(2019)]{labbe2019rtab}
Mathieu Labb{\'e} and Fran{\c{c}}ois Michaud.
\newblock {RTAB-Map} as an open-source lidar and visual simultaneous
  localization and mapping library for large-scale and long-term online
  operation.
\newblock \emph{Journal of Field Robotics}, 36\penalty0 (2):\penalty0 416--446,
  2019.
\newblock \doi{10.1002/rob.21831}.

\bibitem[Latif et~al.(2013)Latif, Cadena, and Neira]{latif2013robust}
Yasir Latif, C{\'e}sar Cadena, and Jos{\'e} Neira.
\newblock Robust loop closing over time for pose graph {SLAM}.
\newblock \emph{The International Journal of Robotics Research}, 32\penalty0
  (14):\penalty0 1611--1626, 2013.
\newblock \doi{10.1177/0278364913498910}.

\bibitem[Lepetit et~al.(2009)Lepetit, Moreno-Noguer, and Fua]{lepetit2009ep}
Vincent Lepetit, Francesc Moreno-Noguer, and Pascal Fua.
\newblock {EPnP}: An accurate {$O(n)$} solution to the {PnP} problem.
\newblock \emph{International Journal of Computer Vision}, 81\penalty0
  (2):\penalty0 155--166, 2009.
\newblock \doi{10.1007/s11263-008-0152-6}.

\bibitem[Leroy et~al.(2024)Leroy, Cabon, and Revaud]{leroy2024mast3r}
Vincent Leroy, Yohann Cabon, and Jerome Revaud.
\newblock Grounding image matching in {3D} with {MASt3R}.
\newblock In \emph{Proceedings of the European Conference on Computer Vision
  (ECCV)}, Lecture Notes in Computer Science, pages 71--91. Springer, 2024.
\newblock \doi{10.1007/978-3-031-73220-1_5}.

\bibitem[Lin et~al.(2026)Lin, Chen, Liew, Chen, Li, Zhao, Peng, Guo, Zhou, Shi,
  Feng, and Kang]{lin2026da3}
Haotong Lin, Sili Chen, Jun~Hao Liew, Donny~Y. Chen, Zhenyu Li, Yang Zhao, Sida
  Peng, Hengkai Guo, Xiaowei Zhou, Guang Shi, Jiashi Feng, and Bingyi Kang.
\newblock {Depth Anything} 3: Recovering the visual space from any views.
\newblock In \emph{Proceedings of the International Conference on Learning
  Representations (ICLR)}, 2026.
\newblock URL \url{https://openreview.net/forum?id=yirunib8l8}.

\bibitem[Lindenberger et~al.(2023)Lindenberger, Sarlin, and
  Pollefeys]{lindenberger2023lightglue}
Philipp Lindenberger, Paul-Edouard Sarlin, and Marc Pollefeys.
\newblock {LightGlue}: Local feature matching at light speed.
\newblock In \emph{Proceedings of the IEEE/CVF International Conference on
  Computer Vision (ICCV)}, pages 17581--17592, 2023.
\newblock \doi{10.1109/ICCV51070.2023.01616}.

\bibitem[Liu et~al.(2022)Liu, Liu, Jiang, Lyu, Wan, Shen, Liang, Fu, Wang, and
  Yi]{hoi4d}
Yunze Liu, Yun Liu, Che Jiang, Kangbo Lyu, Weikang Wan, Hao Shen, Boqiang
  Liang, Zhoujie Fu, He~Wang, and Li~Yi.
\newblock {HOI4D}: A {4D} egocentric dataset for category-level human-object
  interaction.
\newblock In \emph{Proceedings of the IEEE/CVF Conference on Computer Vision
  and Pattern Recognition (CVPR)}, pages 20981--20990, 2022.
\newblock \doi{10.1109/CVPR52688.2022.02034}.

\bibitem[Lowe(2004)]{lowe2004sift}
David~G. Lowe.
\newblock Distinctive image features from scale-invariant keypoints.
\newblock \emph{International Journal of Computer Vision}, 60\penalty0
  (2):\penalty0 91--110, 2004.
\newblock \doi{10.1023/B:VISI.0000029664.99615.94}.

\bibitem[Lowry et~al.(2016)Lowry, S{\"u}nderhauf, Newman, Leonard, Cox, Corke,
  and Milford]{lowry2016vpr}
Stephanie Lowry, Niko S{\"u}nderhauf, Paul Newman, John~J. Leonard, David Cox,
  Peter Corke, and Michael~J. Milford.
\newblock Visual place recognition: A survey.
\newblock \emph{IEEE Transactions on Robotics}, 32\penalty0 (1):\penalty0
  1--19, 2016.
\newblock \doi{10.1109/TRO.2015.2496823}.

\bibitem[Maddern et~al.(2012)Maddern, Milford, and Wyeth]{maddern2011catslam}
Will Maddern, Michael Milford, and Gordon Wyeth.
\newblock {CAT-SLAM}: Probabilistic localisation and mapping using a continuous
  appearance-based trajectory.
\newblock \emph{The International Journal of Robotics Research}, 31\penalty0
  (4):\penalty0 429--451, 2012.
\newblock \doi{10.1177/0278364912438273}.

\bibitem[Maggio and Carlone(2026)]{vggtslam2}
Dominic Maggio and Luca Carlone.
\newblock {VGGT-SLAM} 2.0: Real-time dense feed-forward scene reconstruction.
\newblock In \emph{Proceedings of Robotics: Science and Systems (RSS)}, 2026.
\newblock \doi{10.15607/RSS.2026.XXII.051}.

\bibitem[Maggio et~al.(2025)Maggio, Lim, and Carlone]{vggtslam}
Dominic Maggio, Hyungtae Lim, and Luca Carlone.
\newblock {VGGT-SLAM}: Dense {RGB} {SLAM} optimized on the {SL(4)} manifold.
\newblock In \emph{Advances in Neural Information Processing Systems
  (NeurIPS)}, volume~38, pages 143976--144004, 2025.
\newblock \doi{10.52202/085713-4324}.

\bibitem[Mangelson et~al.(2018)Mangelson, Dominic, Eustice, and
  Vasudevan]{mangelson2018pcm}
Joshua~G. Mangelson, Derrick Dominic, Ryan~M. Eustice, and Ram Vasudevan.
\newblock Pairwise consistent measurement set maximization for robust
  multi-robot map merging.
\newblock In \emph{Proceedings of the IEEE International Conference on Robotics
  and Automation (ICRA)}, pages 2916--2923, 2018.
\newblock \doi{10.1109/ICRA.2018.8460217}.

\bibitem[McDonald et~al.(2013)McDonald, Kaess, Cadena, Neira, and
  Leonard]{mcdonald2013multisession}
John McDonald, Michael Kaess, Cesar Cadena, Jos{\'e} Neira, and John~J.
  Leonard.
\newblock Real-time 6-{DOF} multi-session visual {SLAM} over large-scale
  environments.
\newblock \emph{Robotics and Autonomous Systems}, 61\penalty0 (10):\penalty0
  1144--1158, 2013.
\newblock \doi{10.1016/j.robot.2012.08.008}.

\bibitem[McNemar(1947)]{mcnemar1947}
Quinn McNemar.
\newblock Note on the sampling error of the difference between correlated
  proportions or percentages.
\newblock \emph{Psychometrika}, 12\penalty0 (2):\penalty0 153--157, 1947.
\newblock \doi{10.1007/BF02295996}.

\bibitem[Milford and Wyeth(2012)]{milford2012seqslam}
Michael~J. Milford and Gordon~F. Wyeth.
\newblock {SeqSLAM}: Visual route-based navigation for sunny summer days and
  stormy winter nights.
\newblock In \emph{Proceedings of the IEEE International Conference on Robotics
  and Automation (ICRA)}, pages 1643--1649, 2012.
\newblock \doi{10.1109/ICRA.2012.6224623}.

\bibitem[Murai et~al.(2025)Murai, Dexheimer, and Davison]{murai2025mast3r}
Riku Murai, Eric Dexheimer, and Andrew~J. Davison.
\newblock {MASt3R-SLAM}: Real-time dense {SLAM} with {3D} reconstruction
  priors.
\newblock In \emph{Proceedings of the IEEE/CVF Conference on Computer Vision
  and Pattern Recognition (CVPR)}, pages 16695--16705, 2025.
\newblock \doi{10.1109/CVPR52734.2025.01556}.

\bibitem[Olson and Agarwal(2013)]{olson2013inference}
Edwin Olson and Pratik Agarwal.
\newblock Inference on networks of mixtures for robust robot mapping.
\newblock \emph{The International Journal of Robotics Research}, 32\penalty0
  (7):\penalty0 826--840, 2013.
\newblock \doi{10.1177/0278364913479413}.

\bibitem[Potje et~al.(2024)Potje, Cadar, Araujo, Martins, and
  Nascimento]{potje2024xfeat}
Guilherme Potje, Felipe Cadar, Andr{\'e} Araujo, Renato Martins, and
  Erickson~R. Nascimento.
\newblock {XFeat}: Accelerated features for lightweight image matching.
\newblock In \emph{Proceedings of the IEEE/CVF Conference on Computer Vision
  and Pattern Recognition (CVPR)}, pages 2682--2691, 2024.
\newblock \doi{10.1109/CVPR52733.2024.00259}.

\bibitem[Rublee et~al.(2011)Rublee, Rabaud, Konolige, and
  Bradski]{rublee2011orb}
Ethan Rublee, Vincent Rabaud, Kurt Konolige, and Gary Bradski.
\newblock {ORB}: An efficient alternative to {SIFT} or {SURF}.
\newblock In \emph{Proceedings of the IEEE International Conference on Computer
  Vision (ICCV)}, pages 2564--2571, 2011.
\newblock \doi{10.1109/ICCV.2011.6126544}.

\bibitem[Sarlin et~al.(2019)Sarlin, Cadena, Siegwart, and
  Dymczyk]{sarlin2019hloc}
Paul-Edouard Sarlin, Cesar Cadena, Roland Siegwart, and Marcin Dymczyk.
\newblock From coarse to fine: Robust hierarchical localization at large scale.
\newblock In \emph{Proceedings of the IEEE/CVF Conference on Computer Vision
  and Pattern Recognition (CVPR)}, pages 12708--12717, 2019.
\newblock \doi{10.1109/CVPR.2019.01300}.

\bibitem[Sarlin et~al.(2020)Sarlin, DeTone, Malisiewicz, and
  Rabinovich]{sarlin2020superglue}
Paul-Edouard Sarlin, Daniel DeTone, Tomasz Malisiewicz, and Andrew Rabinovich.
\newblock {SuperGlue}: Learning feature matching with graph neural networks.
\newblock In \emph{Proceedings of the IEEE/CVF Conference on Computer Vision
  and Pattern Recognition (CVPR)}, pages 4937--4946, 2020.
\newblock \doi{10.1109/CVPR42600.2020.00499}.

\bibitem[Sattler et~al.(2018)Sattler, Maddern, Toft, Torii, Hammarstrand,
  Stenborg, Safari, Okutomi, Pollefeys, Sivic, Kahl, and
  Pajdla]{sattler2018benchmarking}
Torsten Sattler, Will Maddern, Carl Toft, Akihiko Torii, Lars Hammarstrand,
  Erik Stenborg, Daniel Safari, Masatoshi Okutomi, Marc Pollefeys, Josef Sivic,
  Fredrik Kahl, and Tomas Pajdla.
\newblock Benchmarking {6DOF} outdoor visual localization in changing
  conditions.
\newblock In \emph{Proceedings of the IEEE/CVF Conference on Computer Vision
  and Pattern Recognition (CVPR)}, pages 8601--8610, 2018.
\newblock \doi{10.1109/CVPR.2018.00897}.

\bibitem[Schmidt et~al.(2025)Schmidt, Daubermann, Mitschke, Blessing, Meyer,
  Enzweiler, and Valada]{schmidt2025rover}
Fabian Schmidt, Julian Daubermann, Marcel Mitschke, Constantin Blessing,
  Stephan Meyer, Markus Enzweiler, and Abhinav Valada.
\newblock {ROVER}: A multiseason dataset for visual {SLAM}.
\newblock \emph{IEEE Transactions on Robotics}, 41:\penalty0 4005--4022, 2025.
\newblock \doi{10.1109/TRO.2025.3577026}.

\bibitem[Sch{\"o}ps et~al.(2017)Sch{\"o}ps, Sch{\"o}nberger, Galliani, Sattler,
  Schindler, Pollefeys, and Geiger]{schops2017eth3d}
Thomas Sch{\"o}ps, Johannes~L. Sch{\"o}nberger, Silvano Galliani, Torsten
  Sattler, Konrad Schindler, Marc Pollefeys, and Andreas Geiger.
\newblock A multi-view stereo benchmark with high-resolution images and
  multi-camera videos.
\newblock In \emph{Proceedings of the IEEE Conference on Computer Vision and
  Pattern Recognition (CVPR)}, pages 2538--2547, 2017.
\newblock \doi{10.1109/CVPR.2017.272}.

\bibitem[Shi et~al.(2020)Shi, Li, Zhao, Tian, Tian, Long, Zhu, Song, Qiao,
  Song, Guo, Wang, Zhang, Qin, Yang, Wang, Chan, and She]{shi2020openloris}
Xuesong Shi, Dongjiang Li, Pengpeng Zhao, Qinbin Tian, Yuxin Tian, Qiwei Long,
  Chunhao Zhu, Jingwei Song, Fei Qiao, Le~Song, Yangquan Guo, Zhigang Wang,
  Yimin Zhang, Baoxing Qin, Wei Yang, Fangshi Wang, Rosa H.~M. Chan, and
  Qi~She.
\newblock Are we ready for service robots? {The} {OpenLORIS-Scene} datasets for
  lifelong {SLAM}.
\newblock In \emph{Proceedings of the IEEE International Conference on Robotics
  and Automation (ICRA)}, pages 3139--3145, 2020.
\newblock \doi{10.1109/ICRA40945.2020.9196638}.

\bibitem[Sturm et~al.(2012)Sturm, Engelhard, Endres, Burgard, and
  Cremers]{sturm2012tum}
J{\"u}rgen Sturm, Nikolas Engelhard, Felix Endres, Wolfram Burgard, and Daniel
  Cremers.
\newblock A benchmark for the evaluation of {RGB-D} {SLAM} systems.
\newblock In \emph{Proceedings of the IEEE/RSJ International Conference on
  Intelligent Robots and Systems (IROS)}, pages 573--580, 2012.
\newblock \doi{10.1109/IROS.2012.6385773}.

\bibitem[S{\"u}nderhauf and Protzel(2012)]{sunderhauf2012switchable}
Niko S{\"u}nderhauf and Peter Protzel.
\newblock Switchable constraints for robust pose graph {SLAM}.
\newblock In \emph{Proceedings of the IEEE/RSJ International Conference on
  Intelligent Robots and Systems (IROS)}, pages 1879--1884, 2012.
\newblock \doi{10.1109/IROS.2012.6385590}.

\bibitem[Suomela et~al.(2024)Suomela, Kalliola, Edelman, and
  K{\"a}m{\"a}r{\"a}inen]{suomela2024placenav}
Lauri Suomela, Jussi Kalliola, Harry Edelman, and Joni-Kristian
  K{\"a}m{\"a}r{\"a}inen.
\newblock {PlaceNav}: Topological navigation through place recognition.
\newblock In \emph{Proceedings of the IEEE International Conference on Robotics
  and Automation (ICRA)}, pages 5205--5213, 2024.

\bibitem[Teed et~al.(2023)Teed, Lipson, and Deng]{teed2023dpvo}
Zachary Teed, Lahav Lipson, and Jia Deng.
\newblock Deep patch visual odometry.
\newblock In \emph{Advances in Neural Information Processing Systems
  (NeurIPS)}, volume~36, pages 39033--39051, 2023.
\newblock \doi{10.52202/075280-1696}.

\bibitem[Tian et~al.(2022)Tian, Chang, Herrera~Arias, Nieto-Granda, How, and
  Carlone]{tian2022kimeramulti}
Yulun Tian, Yun Chang, Fernando Herrera~Arias, Carlos Nieto-Granda, Jonathan~P.
  How, and Luca Carlone.
\newblock {Kimera-Multi}: Robust, distributed, dense metric-semantic {SLAM} for
  multi-robot systems.
\newblock \emph{IEEE Transactions on Robotics}, 38\penalty0 (4):\penalty0
  2022--2038, 2022.
\newblock \doi{10.1109/TRO.2021.3137751}.

\bibitem[Toft et~al.(2022)Toft, Maddern, Torii, Hammarstrand, Stenborg, Safari,
  Okutomi, Pollefeys, Sivic, Pajdla, Kahl, and Sattler]{toft2022longterm}
Carl Toft, Will Maddern, Akihiko Torii, Lars Hammarstrand, Erik Stenborg,
  Daniel Safari, Masatoshi Okutomi, Marc Pollefeys, Josef Sivic, Tomas Pajdla,
  Fredrik Kahl, and Torsten Sattler.
\newblock Long-term visual localization revisited.
\newblock \emph{IEEE Transactions on Pattern Analysis and Machine
  Intelligence}, 44\penalty0 (4):\penalty0 2074--2088, 2022.
\newblock \doi{10.1109/TPAMI.2020.3032010}.

\bibitem[Usenko et~al.(2020)Usenko, Demmel, Schubert, St{\"u}ckler, and
  Cremers]{usenko2020basalt}
Vladyslav Usenko, Nikolaus Demmel, David Schubert, J{\"o}rg St{\"u}ckler, and
  Daniel Cremers.
\newblock Visual-inertial mapping with non-linear factor recovery.
\newblock \emph{IEEE Robotics and Automation Letters}, 5\penalty0 (2):\penalty0
  422--429, 2020.
\newblock \doi{10.1109/LRA.2019.2961227}.

\bibitem[Wang and Agapito(2025)]{wang2025spann3r}
Hengyi Wang and Lourdes Agapito.
\newblock {3D} reconstruction with spatial memory.
\newblock In \emph{Proceedings of the International Conference on 3D Vision
  (3DV)}, pages 78--89, 2025.
\newblock \doi{10.1109/3DV66043.2025.00013}.

\bibitem[Wang and Agapito(2026{\natexlab{a}})]{wang2026amb3r}
Hengyi Wang and Lourdes Agapito.
\newblock {AMB3R}: Accurate feed-forward metric-scale {3D} reconstruction with
  backend.
\newblock In \emph{Proceedings of the IEEE/CVF Conference on Computer Vision
  and Pattern Recognition (CVPR)}, pages 14612--14625, 2026{\natexlab{a}}.

\bibitem[Wang and Agapito(2026{\natexlab{b}})]{wang2026amb3rslam}
Hengyi Wang and Lourdes Agapito.
\newblock {AMB3R-SLAM}: Kilometer-scale {SLAM} with hierarchical backend,
  2026{\natexlab{b}}.
\newblock arXiv preprint arXiv:2609.19518.

\bibitem[Wang et~al.(2026{\natexlab{a}})Wang, Chen, Liu, Ghotavadekar, Da,
  K{\"a}stner, and Soh]{cross1}
Jiaming Wang, Jizhuo Chen, Diwen Liu, Atharva Ghotavadekar, Jiaxuan Da, Linh
  K{\"a}stner, and Harold Soh.
\newblock Change-robust online topological memory for long-term relocalization
  and semantic navigation.
\newblock In \emph{Advances in Neural Information Processing Systems
  (NeurIPS)}, 2026{\natexlab{a}}.
\newblock arXiv:2605.02227.

\bibitem[Wang et~al.(2026{\natexlab{b}})Wang, Chen, Liu, Ghotavadekar, Da,
  K{\"a}stner, and Soh]{cross3}
Jiaming Wang, Jizhuo Chen, Diwen Liu, Atharva Ghotavadekar, Jiaxuan Da, Linh
  K{\"a}stner, and Harold Soh.
\newblock {CROSS} 3: Large-scale and long-term mapping with change-robust
  topological memory.
\newblock Technical report, National University of Singapore,
  2026{\natexlab{b}}.
\newblock arXiv preprint, to appear.

\bibitem[Wang et~al.(2026{\natexlab{c}})Wang, Chen, Liu, Ghotavadekar, Da,
  K{\"a}stner, and Soh]{crosscloud}
Jiaming Wang, Jizhuo Chen, Diwen Liu, Atharva Ghotavadekar, Jiaxuan Da, Linh
  K{\"a}stner, and Harold Soh.
\newblock {CROSS} cloud: Running change-robust relocalization with a remote
  {GPU}.
\newblock Technical report, National University of Singapore,
  2026{\natexlab{c}}.
\newblock arXiv preprint, to appear.

\bibitem[Wang et~al.(2026{\natexlab{d}})Wang, Liu, Chen, Da, Hu, Xue,
  K{\"a}stner, and Soh]{wang2026topobench}
Jiaming Wang, Diwen Liu, Jizhuo Chen, Jiaxuan Da, Jiamo Hu, Zhiwei Xue, Linh
  K{\"a}stner, and Harold Soh.
\newblock {TOPO-Bench}: An open-source topological mapping evaluation framework
  with quantifiable perceptual aliasing.
\newblock In \emph{Proceedings of the IEEE International Conference on Robotics
  and Automation (ICRA)}, pages 2172--2179, 2026{\natexlab{d}}.
\newblock \doi{10.1109/ICRA57385.2026.11696152}.

\bibitem[Wang et~al.(2025{\natexlab{a}})Wang, Chen, Karaev, Vedaldi, Rupprecht,
  and Novotny]{wang2025vggt}
Jianyuan Wang, Minghao Chen, Nikita Karaev, Andrea Vedaldi, Christian
  Rupprecht, and David Novotny.
\newblock {VGGT}: Visual geometry grounded transformer.
\newblock In \emph{Proceedings of the IEEE/CVF Conference on Computer Vision
  and Pattern Recognition (CVPR)}, pages 5294--5306, 2025{\natexlab{a}}.
\newblock \doi{10.1109/CVPR52734.2025.00499}.

\bibitem[Wang et~al.(2026{\natexlab{e}})Wang, Chen, Zhang, Karaev,
  Sch{\"o}nberger, Labatut, Bojanowski, Novotny, Vedaldi, and
  Rupprecht]{wang2026vggtomega}
Jianyuan Wang, Minghao Chen, Shangzhan Zhang, Nikita Karaev, Johannes
  Sch{\"o}nberger, Patrick Labatut, Piotr Bojanowski, David Novotny, Andrea
  Vedaldi, and Christian Rupprecht.
\newblock {VGGT}-{$\Omega$}.
\newblock In \emph{Proceedings of the IEEE/CVF Conference on Computer Vision
  and Pattern Recognition (CVPR)}, pages 21486--21499, 2026{\natexlab{e}}.

\bibitem[Wang et~al.(2025{\natexlab{b}})Wang, Zhang, Holynski, Efros, and
  Kanazawa]{wang2025cut3r}
Qianqian Wang, Yifei Zhang, Aleksander Holynski, Alexei~A. Efros, and Angjoo
  Kanazawa.
\newblock Continuous {3D} perception model with persistent state.
\newblock In \emph{Proceedings of the IEEE/CVF Conference on Computer Vision
  and Pattern Recognition (CVPR)}, pages 10510--10522, 2025{\natexlab{b}}.
\newblock \doi{10.1109/CVPR52734.2025.00983}.

\bibitem[Wang et~al.(2024)Wang, Leroy, Cabon, Chidlovskii, and
  Revaud]{wang2024dust3r}
Shuzhe Wang, Vincent Leroy, Yohann Cabon, Boris Chidlovskii, and Jerome Revaud.
\newblock {DUSt3R}: Geometric {3D} vision made easy.
\newblock In \emph{Proceedings of the IEEE/CVF Conference on Computer Vision
  and Pattern Recognition (CVPR)}, pages 20697--20709, 2024.
\newblock \doi{10.1109/CVPR52733.2024.01956}.

\bibitem[Wang et~al.(2020)Wang, Zhu, Wang, Hu, Qiu, Wang, Hu, Kapoor, and
  Scherer]{wang2020tartanair}
Wenshan Wang, Delong Zhu, Xiangwei Wang, Yaoyu Hu, Yuheng Qiu, Chen Wang, Yafei
  Hu, Ashish Kapoor, and Sebastian Scherer.
\newblock {TartanAir}: A dataset to push the limits of visual {SLAM}.
\newblock In \emph{Proceedings of the IEEE/RSJ International Conference on
  Intelligent Robots and Systems (IROS)}, pages 4909--4916, 2020.
\newblock \doi{10.1109/IROS45743.2020.9341801}.

\bibitem[Wang et~al.(2026{\natexlab{f}})Wang, Zhou, Zhu, Chang, Zhou, Li, Chen,
  Pang, Shen, and He]{wang2025pi3}
Yifan Wang, Jianjun Zhou, Haoyi Zhu, Wenzheng Chang, Yang Zhou, Zizun Li, Junyi
  Chen, Jiangmiao Pang, Chunhua Shen, and Tong He.
\newblock {$\pi^3$}: Permutation-equivariant visual geometry learning.
\newblock In \emph{Proceedings of the International Conference on Learning
  Representations (ICLR)}, 2026{\natexlab{f}}.
\newblock URL \url{https://openreview.net/forum?id=DTQIjngDta}.

\bibitem[Wilcoxon(1945)]{wilcoxon1945}
Frank Wilcoxon.
\newblock Individual comparisons by ranking methods.
\newblock \emph{Biometrics Bulletin}, 1\penalty0 (6):\penalty0 80--83, 1945.
\newblock \doi{10.2307/3001968}.

\bibitem[Wortsman et~al.(2022)Wortsman, Ilharco, Kim, Li, Kornblith, Roelofs,
  Gontijo~Lopes, Hajishirzi, Farhadi, Namkoong, and Schmidt]{wortsman2022wise}
Mitchell Wortsman, Gabriel Ilharco, Jong~Wook Kim, Mike Li, Simon Kornblith,
  Rebecca Roelofs, Raphael Gontijo~Lopes, Hannaneh Hajishirzi, Ali Farhadi,
  Hongseok Namkoong, and Ludwig Schmidt.
\newblock Robust fine-tuning of zero-shot models.
\newblock In \emph{Proceedings of the IEEE/CVF Conference on Computer Vision
  and Pattern Recognition (CVPR)}, pages 7949--7961, 2022.
\newblock \doi{10.1109/CVPR52688.2022.00780}.

\bibitem[Xu et~al.(2021)Xu, Fischer, S{\"u}nderhauf, and
  Milford]{xu2021topometric}
Ming Xu, Tobias Fischer, Niko S{\"u}nderhauf, and Michael Milford.
\newblock Probabilistic appearance-invariant topometric localization with new
  place awareness.
\newblock \emph{IEEE Robotics and Automation Letters}, 6\penalty0 (4):\penalty0
  6985--6992, 2021.
\newblock \doi{10.1109/LRA.2021.3096745}.

\bibitem[Yang et~al.(2020)Yang, Antonante, Tzoumas, and Carlone]{yang2020gnc}
Heng Yang, Pasquale Antonante, Vasileios Tzoumas, and Luca Carlone.
\newblock Graduated non-convexity for robust spatial perception: From
  non-minimal solvers to global outlier rejection.
\newblock \emph{IEEE Robotics and Automation Letters}, 5\penalty0 (2):\penalty0
  1127--1134, 2020.
\newblock \doi{10.1109/LRA.2020.2965893}.

\bibitem[Zadrozny and Elkan(2002)]{zadrozny2002isotonic}
Bianca Zadrozny and Charles Elkan.
\newblock Transforming classifier scores into accurate multiclass probability
  estimates.
\newblock In \emph{Proceedings of the ACM SIGKDD International Conference on
  Knowledge Discovery and Data Mining (KDD)}, pages 694--699, 2002.
\newblock \doi{10.1145/775047.775151}.

\bibitem[Zheng et~al.(2023)Zheng, Harley, Shen, Wetzstein, and
  Guibas]{pointodyssey}
Yang Zheng, Adam~W. Harley, Bokui Shen, Gordon Wetzstein, and Leonidas~J.
  Guibas.
\newblock {PointOdyssey}: A large-scale synthetic dataset for long-term point
  tracking.
\newblock In \emph{Proceedings of the IEEE/CVF International Conference on
  Computer Vision (ICCV)}, pages 19798--19808, 2023.
\newblock \doi{10.1109/ICCV51070.2023.01818}.

\end{thebibliography}

%======================================================================================================================
\clearpage
\appendices

\section{Implementation Details}
\label{app:impl}

\textit{Pass and covisibility.} Images are centre-cropped to an aspect ratio between 0.5 and 2 and resized to 512\,px on
the longer side. Since the model assumes that the principal point lies at the image centre, we rotate the predicted
cameras into the calibrated camera frame, which removes a yaw bias of about $1^\circ$ on KITTI. We also tested reduced
precision (FP8) for the pass, but rejected it because it shifted poses by up to 44\,cm. A reference is valid when its covisibility reaches 0.15 (0.10 on KITTI and ROVER) and its distance is at
most 40\,m. The geometric score uses a $48\times48$ grid of pixels whose depth confidence lies above the 30\% quantile and a
depth tolerance $\epsilon=0.15$. The covisibility head maps the final camera token and the mean register token of a view
(2$\times$2048 values) to a 256-dimensional embedding and the pair feature $[\mathbf{a}\odot\mathbf{b},
|\mathbf{a}-\mathbf{b}|]$ to one logit (2.4\,M parameters). Its isotonic map has 138 knots and was fitted on 600 held-out
training windows. The current view becomes a permanent keyframe when the best retrieval score is below 0.75 or the best
covisibility is below 0.35, and a proposal cluster with at least two references at a covisibility of 0.3 or more counts as
three frames of evidence. In the \vggtx{} modes, observations run after 0.3\,m or 0.15\,rad of motion or at every third
frame, and at every frame during the first ten frames of a session, while \pnp{} observes every frame. Retrieval (BoQ, top
10) is reused while the robot moves less than 0.2\,m and 0.15\,rad.

\textit{Anchor fusion (monocular).} Each scale sample $s_j$ receives the weight
$w_j=\omega_j\,(\hat b_j/\max_k\hat b_k)\,\exp(-\theta_j^2/2\sigma_\theta^2)\exp(-(\ell_j-\tilde\ell)^2/2\hat\sigma_\ell^2)$,
with $\ell_j=\log s_j$, $\tilde\ell$ the median of the $\ell_j$, $\hat\sigma_\ell=\max(1.4826\,\mathrm{MAD},0.15)$, $\hat
b_j$ the predicted baseline, $\theta_j$ the rotation disagreement ($\sigma_\theta=10^\circ$), and $\omega_j=1$ for map
anchors and 0.5 for odometry anchors. Anchors with a rotation error above $20^\circ$ or, for stereo and map anchors, a
direction cosine below 0.5 are rejected. When the coefficient of variation of the samples is below 0.2, we take their
weighted mean, and otherwise the weighted Huber location of \cref{eq:anchors}. The weighted log-spread $\hat\sigma_s$
inflates the translation noise of each measurement by $\hat\sigma_s\lVert\mathbf{t}_i\rVert$. The odometry anchor requires
at least 0.15\,m of motion, map pairs are 0.5 to 60\,m apart (at most eight), and the two keyframes of a pair must reach a
covisibility of 0.15 with each other.

\textit{Depth scale (RGB-D).} Trusted pixels have a measured depth of 0.2 to 10\,m and a model confidence of at least the
median, and a view needs 200 of them.

\textit{Window graph.} We solve the graph with Gauss--Newton iterations and Huber kernels and marginalize the oldest node
into a prior. The window holds the last 20 visual measurements, and the keyframe of a measurement pass is replaced
once it is 2\,s old. Relative-pose factors use a rotation noise of $0.5^\circ$ combined in quadrature with 5\% of the angle
and a translation noise of 3\% of the predicted length. Gauge links are used when the spread of the log-ratio is below
0.25. The learned depth factor has a noise floor of 0.15 in log scale, and the stereo depth factor a floor of 0.02. The
window also estimates a small correction of the rotation magnitudes predicted by the model. The rotation gate accepts
deviations up to $\max(2^\circ,3\sigma_{\mathrm{gyro}})$. The monocular translation gate rejects a pass whose length
differs from the IMU prediction by more than a factor of 1.5 and whose velocity lies more than $4\sigma$ away, while the
last five rotation tests passed. In the stereo mode, the IMU instead arbitrates between the pass and the motion of corners
tracked in the stereo images. The graph reports motion after four nodes, once the standard deviation of the current
log-scale is below 0.35.

\textit{Back end.} The visual noise is $0.03+0.02d$\,m and $0.003+0.001d$\,rad at a distance $d$, and the odometry noise is
$k\,L/\sqrt{n}$ plus a floor for a motion $L$ integrated from $n$ readings; the modes with Basalt odometry use a lower
odometry noise. All tests use a $\chi^2$ threshold at a confidence of 0.999, and the modes with the vertical gate (below)
also test proposals for the tracked hypothesis with a 6-DoF innovation gate at a confidence of 0.99. The online noise
scales are bounded to $[1,5]$, and the prior test inflates the standard deviation of the chain by a factor of 2. A
measurement of a keyframe from the same session enters the graph only if the odometry chain between its endpoints is at
least twice as uncertain as the measurement itself, because measurements of the keyframes just behind the robot repeat the
correlated error of the estimator. For the same reason, only the nearest verified loop edge of each pass enters the graph,
since all references of a pass share its error. The noise of edges to a stored map is refitted from the residuals of that
map when it is saved. A hypothesis merge is rejected when more than half of its edges remain outliers in the
posterior test. Mapping sessions do not adopt or merge hypotheses, except in the monocular mode with DPVO and an IMU. The
scale guard uses windows of 30 observations and a band of $[\frac12,2]$ times the long-term ratio. The stereo modes with
wheel or Basalt odometry and the monocular modes with wheel odometry, an IMU, or DPVO with an IMU add two rules for joining
a stored map: the placement rule, which requires a placement to be supported at six or more steps and at twice the steps
of any competing placement, and a vertical gate that withdraws a session anchor whose edge fails the posterior test, which
prevents merges onto the wrong floor of a building.

\textit{Fine-tuning.} Stage 1 trains aggregator blocks 9--24, the camera and register tokens and the heads for 10k steps on
19 datasets (TartanAir, Map-free, Hypersim, Virtual KITTI~2, MegaDepth, uCO3D, CO3D, BlendedMVS, MVS-Synth, WildRGB-D,
PandaSet, Spring, Unreal4K, ScanNet++, ScanNet, ARKitScenes, Waymo, DL3DV and BEDLAM) with a learning rate of $10^{-5}$ and
an exponential moving average. Stage 2 adds close-range and people data~\cite{hoi4d,pointodyssey,dynamicreplica} for 3k
steps. The weights are then blended (0.7 fine-tuned, 0.3 released). Because the blend changes the features of the backbone, the
covisibility head is trained last, for 3k steps on the frozen blend, and its isotonic calibration (\cref{sec:covis}) is
fitted afterwards. The same stage trains a metric-scale head, which the released modes do not use. Cross-session windows are sampled with a probability of 0.3 to 0.6 where multi-session data
exist, wrong-place windows with a probability of 0.2, and groups of two or three negatives with a probability of 0.1 to
0.3, half of them from the five places whose descriptor is closest to the query. The loss is
$5\mathcal{L}_{\mathrm{cam}}+\mathcal{L}_{\mathrm{depth}}+\mathcal{L}_{\mathrm{point}}
+\mathcal{L}_{\mathrm{scale}}+\mathcal{L}_{\mathrm{covis}}+\mathcal{L}^{\mathrm{pose}}_{\mathrm{dist}}
+0.5\,\mathcal{L}^{\mathrm{depth}}_{\mathrm{dist}}$. The pose and depth losses apply only to frames that are linked to the
query through overlapping views or belong to the session of the query. On sequential windows of datasets whose poses come from
structure-from-motion, the ground-truth camera loss is down-weighted (0.2) and the pose distillation up-weighted (5), since
we expect these poses to be no more accurate than the predictions of the model.

\textit{Tracking analysis (\cref{sec:tracking}).} A tracking loss of ORB-SLAM3 starts when its tracking state leaves ``OK''
after initialization and ends when the state is ``OK'' in two consecutive frames. We count losses of at least one second,
and losses of its two configurations that overlap form one place, which extends from 1.5\,s before its first lost frame to
its last one. FAST corners are counted in the left stereo image at the first detection threshold of our ORB-SLAM3
settings, and a pass has a near-blank view when its previous or its current frame contains at most 13 of them. When the
odometry of RTAB-Map is lost, it restarts from its last pose, so we count it as lost where its position stands still for at
least 0.5\,s while the ground truth moves, which is consistent with the losses that its log reports. At a turn, we consider
the passes and the frame-to-frame rotations of the baselines from 1\,s before to 3\,s after the first lost frame, and the
rotation error of a baseline is that of its relative pose over the two seconds centred on this frame. The distance that
passes measure is the sum of the lengths of their translations, each scaled by the scale that the window graph estimates
for its pass, and the distances of the monocular baselines are scaled by their $\mathrm{Sim}(3)$ scale. These quantities
and the drift curves of \cref{fig:tracking}, which align each system with the ground truth at the first frame of the
segment, use the poses that a system reports online. AMB3R-SLAM reports only final poses, and VGGT-SLAM~2.0 only those of
its keyframes, so it has no curve. The record of the passes and the drift curve of \crosstwo{}, which is the odometry of its
window graph, come from a separate run of the released code on another GPU type, whose errors differ from those of the
benchmark run by at most 0.05\,m on 20 of the 22 sequences and by at most 0.16\,m on the other two.

\textit{Loop-closure analysis (\cref{sec:loops}).} A loop edge is an informative visual edge of the final pose graph
between keyframes of the same session, and it is correct when its translation error is at most 0.3\,m plus 10\% of its
length and its rotation error at most $10^\circ$. The overlap of an offered keyframe with the current view is the share of
its depth points that the ground-truth poses move into the current camera with a consistent depth.

\textit{Threshold sweeps (\cref{sec:precision}).} Each baseline builds its maps once with the settings of our
other experiments, and every setting relocalizes the same 215 OpenLORIS trials in these maps. RTAB-Map with its
visual-inertial odometry (RGB-D) varies its inlier threshold from 6 to 50. ORB-SLAM3 (RGB-D, with and without an IMU)
scales every match and inlier count of its place-recognition check by 0.25 to 2 and requires one to three confirming
keyframes. VGGT-SLAM~2.0 varies its retrieval threshold from 0.80 to 1.25, and AMB3R-SLAM its residual gate from 0.04 to
0.32 and its overlap gate from 0.06 to 0.40. At these settings, the sweep reproduces the success of the other experiments to
within two trials, except for ORB-SLAM3, which relocalizes five to six fewer trials because its 24 parallel real-time
instances shared one fully loaded machine; all of its settings ran under the same load.

\textit{SLAM baselines built on learned geometry.} None of these systems can store and reload a map, so we run the map
session once and keep the state that it ends with. Every T3 trial and T2 query session then starts from this state as a
new session without a pose. For MASt3R-SLAM, this state is the map in memory (keyframes, factor graph and retrieval
database), and a trial starts in its relocalization mode. VGGT-SLAM~2.0 and AMB3R-SLAM restore their submaps, submap poses
and retrieval index from files, and a trial starts a new chain of submaps whose first submap is fixed at the origin. The
trial joins the map through the loop closure of the system and has no pose in the map before that. When the first loop
closure to the map is accepted, we move the submaps of the trial to the pose that this loop implies before the pose graph
is optimized. If they stay at the origin, VGGT-SLAM~2.0 leaves this loop unsatisfied in 30 of the 207 trials of the real
robot experiment, which then end beyond the upper threshold, and no other outcome changes. AMB3R-SLAM keeps the stored map
fixed and verifies a loop between query and map with its geometric test, but not with its drift and adjacency gates, which
assume a path through the chain of submaps between the two ends. LingBot-Map restores the streaming state that it reaches at
the end of the map session. VGGT-SLAM~2.0 runs with its default of 16 new keyframes per submap, and MASt3R-SLAM with its
evaluation configuration, which takes every second frame and lets the back end finish each keyframe before the next frame.

\section{Reference Poses for the Real Robot Experiment}
\label{app:robot}

The quadruped of \cref{sec:robot} has no ground truth. We compute its reference poses offline from the depth of the D455,
the leg odometry and a dense matcher.

\textit{Registration.} For a pair of frames, RoMa~\cite{edstedt2024roma} proposes correspondences, and we estimate the
relative pose with PnP from the measured depth, in both directions and on points above the ground, since the repeating
texture of a floor supports wrong poses. We accept a registration when the two directions agree, the inliers cover both
images, the two depth maps agree under the pose, and, for at least 40\% of the depth pixels of each frame, the dense match
lies where the pose predicts it. This last test rejects perceptually aliased objects and corridors that pass the other
tests, and we set its threshold on OpenLORIS pairs with ground truth.

\textit{Pose graphs.} The leg odometry reads short, by 12--15\% compared to the D455 and by 9--10\% compared to the stereo
depth of the ZED~2i, so we first rescale it in each recording. The mapping session then forms a planar pose graph with loop
closures between its passes, and each test recording forms a graph whose frames are anchored to map frames by
registrations. A loop or an anchor enters a graph only if its neighbours confirm it through the odometry, and a group of
loops only if the correction it asks for is plausible for the distance walked. A test sequence without an anchor of its
own takes its pose from the neighbouring sequences through the odometry. We measure the error of this transport by leaving
anchors out, and a sequence stays without a reference when this error can exceed 0.3 times the lower threshold.

\textit{Accuracy.} A reference pose is valid relative to the passes of the mapping session to which its anchors tie it, so
the scorer chooses the map keyframe among those. For the OpenLORIS office, the references built in this way deviate from
the motion-capture poses by 0.02\,m in the median, and for a home and a long corridor by 0.12--0.14\,m in the median, about
0.3\,m at the 90th percentile and at most 0.7\,m. Of the 216 test sequences, 188 are anchored, 19 take their pose by
transport and 9 remain without a reference, of which 8 are daytime sequences outdoors. If the reference of a sequence were
wrong by 0.3\,m, the outcome would change in at most 4 of the 207 trials of a system at the lower threshold and in none at
the upper threshold.

\textit{Inertial data.} The released recordings contain no camera IMU, so the inertial configurations use the body IMU of
the robot (196\,Hz), which we extracted from the raw recordings on the clock of the camera frames. Since the robot turns
mostly about the vertical axis, frame-to-frame camera rotations constrain the tilt of each camera relative to the IMU well
and its heading poorly. We therefore estimate the tilt and the time offset of each camera from these rotations and take the
heading from the mount, after which the calibrations of the two mapping sessions agree to $1.0^\circ$ (D455) and $0.4^\circ$
(ZED~2i). The noise densities are measured while the robot walks, so they include its vibration.

\textit{Controls.} As a check of the calibration and the odometry convention, each system also relocalizes 20 windows of
each mapping session in its own map. \crosstwo{}, \pnp{} and RTAB-Map succeed in all windows except one of RTAB-Map stereo
outdoors, whereas VGGT-SLAM~2.0 succeeds in 26 of the 40 windows. For ORB-SLAM3, as on the other datasets, a query pose
counts once the query has been merged into the largest part of its atlas. Without an IMU, it succeeds in 22 of the 40
windows with stereo and in 15 with RGB-D, and in 21 of 22 and 15 of 18 of the windows that lie mostly in this part. Its
monocular configuration relocalizes in 1 of the 207 trials. We crop the rectified ZED pair to the rectangle that is valid in
both images. With the black borders left in, stereo \crosstwo{} relocalizes in 84 of the 89 indoor trials, compared to 87
with the cropped pair.

\section{Recovery from Lost Tracks}
\label{app:recovery}

Tracking can fail entirely, for instance when a camera is covered or a sensor drops out, and the belief can then no longer
be propagated. \crosstwo{} handles such a lost track by starting a new session in the map built so far, as if the map had
been saved and loaded again. The track restarts without a pose in the map and joins it through the same relocalization,
placement rule and tests as a session that loads a stored map, and until it joins, the system reports no pose. A track that
is lost again before its session joins stays in that session, and in a run that builds its own map, such a session joins
only through the verified merge. Only a stream in which the odometry reports a restart can trigger this path, and no
stream of the other experiments contains one.

\textit{Protocol.} We cut every input for 10\,s at random times while the robot moves on, in the query sessions of
OpenLORIS (about one blackout every 30\,s, 24--25 that the map covers) and ROVER (one every 60\,s, 86 blackouts). The
frames of the blackout are removed, and the odometry misses the motion over it, so that when the inputs return, the robot
is 1--14\,m from where it was (median 6.6\,m on OpenLORIS and 4.0\,m on ROVER) and has turned by up to $173^\circ$. No
tracker can bridge such a gap, so the system must relocalize. The first frame after a blackout is marked as an odometry
restart, as a driver reports an odometry source that failed and came back. ORB-SLAM3 and RTAB-Map with its own odometry
notice the gap in the images, whereas RTAB-Map with external odometry cannot be told in its wrapper. A system has recovered
when its error, measured against the pose implied by the map, falls below the lower threshold and stays there for 0.5\,s
before the next blackout, and it reports a wrong pose when its pose lies beyond the upper threshold for at least 1\,s
after the blackout.

\begin{table}[t]
  \centering
  \caption{\textbf{Recovery after 10\,s blackouts in a stored map}: share of blackouts after which the system has a
  correct pose again, the share within 5\,s, the median time to recover, and the share after which it reports a wrong pose
  for at least 1\,s. RTAB-Map (own) uses its visual odometry, and RTAB-Map (ext.) the external odometry without being told
  of the restart.}
  \label{tab:recovery}
  \footnotesize
  \setlength{\tabcolsep}{3pt}
  \begin{tabular}{@{}lcccc@{}}
    \toprule
    system & recovered & within 5\,s & median & wrong \\
    \midrule
    \multicolumn{5}{@{}l}{\textit{ROVER, 86 blackouts}} \\
    \crosstwo{} stereo     & \textbf{0.92} & \textbf{0.80} & 0.7\,s & 0.14 \\
    \crosstwo{} RGB-D      & 0.91 & 0.76 & 0.7\,s & 0.19 \\
    \pnp{} RGB-D           & \textbf{0.92} & 0.77 & 0.7\,s & 0.16 \\
    ORB-SLAM3 stereo       & 0.29 & 0.17 & 0.7\,s & 0.16 \\
    ORB-SLAM3 RGB-D        & 0.36 & 0.22 & 1.2\,s & \textbf{0.00} \\
    RTAB-Map stereo (own)  & 0.20 & 0.12 & 3.7\,s & 0.29 \\
    RTAB-Map RGB-D (own)   & 0.36 & 0.17 & 5.9\,s & 0.44 \\
    RTAB-Map stereo (ext.) & 0.26 & 0.15 & 2.9\,s & 0.42 \\
    RTAB-Map RGB-D (ext.)  & 0.27 & 0.19 & 2.0\,s & 0.56 \\
    \midrule
    \multicolumn{5}{@{}l}{\textit{OpenLORIS, 24--25 blackouts}} \\
    \crosstwo{} stereo     & \textbf{0.83} & 0.58 & 0.95\,s & 0.21 \\
    \crosstwo{} RGB-D      & 0.72 & \textbf{0.68} & 0.45\,s & 0.24 \\
    \crosstwo{} mono       & 0.76 & 0.64 & 0.6\,s & 0.20 \\
    \pnp{} RGB-D           & 0.80 & 0.60 & 1.55\,s & 0.24 \\
    ORB-SLAM3 stereo       & 0.38 & 0.12 & 8.8\,s & \textbf{0.12} \\
    ORB-SLAM3 RGB-D        & 0.28 & 0.12 & 5.3\,s & \textbf{0.12} \\
    RTAB-Map stereo (own)  & 0.58 & 0.21 & 7.2\,s & 0.62 \\
    RTAB-Map RGB-D (own)   & 0.44 & 0.24 & 1.5\,s & 0.64 \\
    RTAB-Map stereo (ext.) & 0.25 & 0.08 & 6.6\,s & 0.50 \\
    RTAB-Map RGB-D (ext.)  & 0.20 & 0.08 & 15.4\,s & 0.52 \\
    \bottomrule
  \end{tabular}
\end{table}

\textit{Results.} \Cref{tab:recovery} shows that \crosstwo{} has a correct pose again after 83\% of the indoor and 92\% of
the outdoor blackouts, typically within a second, whereas ORB-SLAM3 and RTAB-Map recover after at most 58\% of the indoor
and 36\% of the outdoor blackouts, mostly after many seconds or after reporting a wrong pose. In the five ROVER sessions recorded in daylight or at dusk, stereo
\crosstwo{} recovers after every blackout and never reports a wrong pose. Much of the gap to the baselines is relocalization
across sessions, since the baselines often had no pose in the stored map before the blackout. Given a correct pose before a
ROVER blackout, they recover after 61--80\% of the blackouts, compared with 95\% for \crosstwo{}. The recovery is only as
good as the relocalization at that place: in the perceptually aliased OpenLORIS corridor (4 of 8 blackouts) and at night on
ROVER (12 of 21), \crosstwo{} rejoins the map at a wrong place. \pnp{} recovers about as well as \crosstwo{} on both datasets,
likely because after a blackout the robot relocalizes against keyframes that it took minutes earlier, under the same
conditions, where feature matching works. The recovery therefore comes from the belief, the back end and the handling of a lost track
rather than from the foundation model, whose advantage shows across sessions.

\textit{Handling of lost tracks.} The handling of a lost track decides whether the robot obtains the pose that its belief
finds. If a lost track only restarts the tracked hypothesis in a new frame, as in the original CROSS, stereo \crosstwo{} still
recovers after 79\% of the same OpenLORIS blackouts, but after a median of 7.0\,s, and it reports a wrong pose after 92\% of them. If the
system is not told about the restart and the odometry silently misses the motion, its most likely hypothesis is correct
again after a median of 1.1\,s, but the published pose follows only after 6.9\,s.

\textit{Mapping with blackouts.} With the same blackouts during mapping, no system keeps a correct map. ORB-SLAM3 leaves
most stretches after a blackout as separate maps, RTAB-Map keeps one graph but continues from the frozen pose and rarely
corrects it, and \crosstwo{} rejoins most stretches, a third of them at a wrong place. When a blackout ends, the partial map
often contains no view similar to the robot's, for example because the robot stands where it has been but faces the other
way, and \vggtx{} can then register the view to a perceptually aliased place, the weakness that \cref{sec:limits} describes
for places outside the map.

\section{Full Result Tables}
\label{app:tables}

\Cref{tab:app-cross} lists every configuration of \crosstwo{}, \pnp{} and the original CROSS, including those with
visual odometry (DPVO~\cite{teed2023dpvo}) and a monocular variant that uses Depth Anything~3 depth with two-view matching
in a separate monocular back end, and \cref{tab:app-base} lists every baseline configuration. All cells follow the
protocol of \cref{sec:setup}, and T2 and T3 give the lower / upper threshold.

\begin{table*}[t]
  \centering
  \caption{\textbf{All configurations of \crosstwo{}, \pnp{} and CROSS.} T1: ATE of the final trajectory, mean over the
  finished sequences of KITTI (RGB-D with stereo depth), OpenLORIS and ROVER; scale error (\cref{sec:setup}); broken runs of
  the 30 OpenLORIS and ROVER sequences (crashed, under 80\% of the frames, or a fragmented map). T2: localization recall (LR);
  T3: relocalization success (RS); both at the lower / upper threshold, and robot: the real robot experiment, where ext.\ is
  the leg odometry and IMU the body IMU. Odometry: ext.\ = the odometry of the dataset, Basalt = stereo-inertial odometry
  (OpenLORIS cells repeat the ext.\ row), DPVO = visual odometry, DPVO + IMU = DPVO with an inertial scale filter, IMU =
  the window graph. DA3 mono: the monocular variant of \cref{sec:registration}. ($k$/$N$\,\xmark): $k$ of $N$ sequences
  failed and are left out of the mean. --: not run.}
  \label{tab:app-cross}
  \scriptsize
  \setlength{\tabcolsep}{2.1pt}
  \begin{tabular}{@{}llcccccccccccc@{}}
    \toprule
    & & \multicolumn{5}{c}{T1} & \multicolumn{3}{c}{T2 LR} & \multicolumn{4}{c}{T3 RS} \\
    \cmidrule(lr){3-7}\cmidrule(lr){8-10}\cmidrule(lr){11-14}
    & & \multicolumn{3}{c}{ATE (m)} & & & & & & & & & \\
    \cmidrule(lr){3-5}
    estimator & odometry & KITTI & OpenLORIS & ROVER & scale err. & broken & OpenLORIS & ROVER & SimChange & OpenLORIS & ROVER & SimChange & robot \\
    \midrule
    PnP RGB-D & ext. & 1.85 & 0.76 & 0.14 & 0.9\% & 0/30 & 0.45/0.69 & 0.98/0.98 & 0.89/0.97 & 0.59/0.67 & 0.76/0.76 & 0.94/0.95 & 0.874/0.874 \\
    PnP RGB-D & Basalt & 2.78 & 0.76 & 0.64 & 2.2\% & 0/30 & 0.45/0.69 & 0.98/0.99 & 0.95/0.97 & 0.59/0.67 & 0.76/0.77 & 0.94/0.95 & -- \\
    PnP RGB-D & DPVO & 5.33 & 5.27 & 1.27 & 2.9\% & 0/30 & 0.31/0.43 & 0.95/0.96 & 0.75/0.94 & 0.58/0.67 & 0.71/0.71 & 0.91/0.93 & -- \\
    \vggtx{} RGB-D & ext. & 1.98 & 0.67 & 0.10 & 0.8\% & 0/30 & 0.72/0.82 & 0.99/0.99 & 0.98/0.98 & 0.73/0.81 & 0.95/0.96 & 0.97/0.97 & 0.995/0.995 \\
    \vggtx{} RGB-D & Basalt & 2.95 & 0.67 & 0.64 & 2.1\% & 0/30 & 0.72/0.82 & 0.99/0.99 & 0.95/0.98 & 0.73/0.81 & 0.96/0.96 & 0.95/0.97 & -- \\
    \vggtx{} stereo & ext. & 1.88 & 0.82 & 0.09 & 0.9\% & 0/30 & 0.65/0.82 & 0.99/1.00 & 0.97/0.98 & 0.76/0.84 & 0.96/0.97 & 0.96/0.97 & 0.966/0.976 \\
    \vggtx{} stereo & Basalt & 2.99 & 0.82 & 0.56 & 2.2\% & 0/30 & 0.65/0.82 & 0.99/1.00 & 0.94/0.96 & 0.76/0.84 & 0.96/0.97 & 0.95/0.96 & -- \\
    \vggtx{} stereo & DPVO & 5.46 & 1.11 & 0.65 & 2.9\% & 0/30 & 0.45/0.61 & 0.99/1.00 & 0.89/0.96 & 0.68/0.79 & 0.87/0.88 & 0.93/0.94 & -- \\
    \vggtx{} stereo & IMU & 13.10 & 0.67 & 2.09 & 3.0\% & 0/30 & 0.81/0.90 & 0.95/0.97 & 0.98/0.98 & 0.77/0.87 & 0.95/0.95 & 0.97/0.97 & 0.961/0.961 \\
    \vggtx{} mono & ext. & 1.95 & 0.66 & 0.09 & 0.8\% & 0/30 & 0.72/0.82 & 0.99/1.00 & 0.99/0.99 & 0.72/0.80 & 0.96/0.97 & 0.96/0.97 & 0.976/0.986 \\
    \vggtx{} mono & Basalt & 2.95 & 0.66 & 0.63 & 2.1\% & 0/30 & 0.72/0.82 & 0.98/0.98 & 0.96/0.98 & 0.72/0.80 & 0.96/0.97 & 0.95/0.96 & -- \\
    \vggtx{} mono & DPVO & 14.98 & 3.05 & 38.78 & 54\% & 0/30 & 0.40/0.48 & 0.03/0.09 & 0.69/0.96 & 0.63/0.75 & 0.33/0.38 & 0.93/0.96 & -- \\
    \vggtx{} mono & DPVO + IMU & 18.76 & 3.25 & 18.52 & 18\% & 0/30 & 0.37/0.55 & 0.40/0.64 & 0.96/0.97 & 0.60/0.70 & 0.86/0.91 & 0.96/0.97 & -- \\
    \vggtx{} mono & IMU & 30.65 & 0.64 & 6.64 & 8.3\% & 0/30 & 0.58/0.78 & 0.56/0.89 & 0.97/0.98 & 0.67/0.77 & 0.69/0.79 & 0.95/0.96 & 0.957/0.971 \\
    DA3 mono & ext. & 1.45 & 0.78 & 0.16 & 0.8\% & 0/30 & 0.45/0.72 & 0.97/0.99 & 0.92/0.97 & 0.59/0.68 & 0.69/0.70 & 0.94/0.94 & -- \\
    DA3 mono & Basalt & 2.78 & 0.78 & 0.62 & 2.2\% & 0/30 & 0.45/0.72 & 0.96/0.99 & 0.89/0.96 & 0.59/0.68 & 0.69/0.70 & 0.93/0.94 & -- \\
    DA3 mono & DPVO & 17.70 & 4.39 & 17.29 (1/8\,\xmark) & 42\% & 1/30 & 0.38/0.47 & 0.02/0.15 & 0.39/0.74 & 0.51/0.60 & 0.42/0.46 & 0.84/0.86 & -- \\
    \midrule
    CROSS~\cite{cross1} RGB-D & ext. & 91.16 & 2.69 & 6.55 & 9.7\% & 0/30 & 0.26/0.27 & 0.09/0.27 & -- & 0.17/0.17 & 0.53/0.53 & -- & 0.053/0.106 \\
    \bottomrule
  \end{tabular}
\end{table*}

\begin{table*}[t]
  \centering
  \caption{\textbf{All baseline configurations.} Columns as in \cref{tab:app-cross}; on the robot, + ext.\ is the leg
  odometry. ($k$/$N$\,\xmark): $k$ of $N$ sequences or query sessions failed; $^a$\,1 of 17 and $^b$\,14 of 43 query
  sessions failed. Scale error: $^\ast$\,mean over the datasets with a finished run. RTAB-Map with its own VIO builds its
  outdoor robot maps in more than the 2\,h allowed per session, so its outdoor robot trials count as failures.
  $^\dagger$\,LingBot-Map has no step that links a query to the map, so all of its poses count. $^\ddagger$\,Five evenly
  spaced trials per query session. --: not run.}
  \label{tab:app-base}
  \scriptsize
  \setlength{\tabcolsep}{2.0pt}
  \begin{tabular}{@{}lcccccccccccc@{}}
    \toprule
    & \multicolumn{5}{c}{T1} & \multicolumn{3}{c}{T2 LR} & \multicolumn{4}{c}{T3 RS} \\
    \cmidrule(lr){2-6}\cmidrule(lr){7-9}\cmidrule(lr){10-13}
    & \multicolumn{3}{c}{ATE (m)} & & & & & & & & & \\
    \cmidrule(lr){2-4}
    configuration & KITTI & OpenLORIS & ROVER & scale err. & broken & OpenLORIS & ROVER & SimChange & OpenLORIS & ROVER & SimChange & robot \\
    \midrule
    ORB-SLAM3 RGB-D & 14.42 & 0.72 & 0.95 & 3.0\% & 12/30 & 0.12/0.17 & 0.37/0.38 & 0.69/0.73 & 0.18/0.25 & 0.05/0.05 & 0.61/0.62 & 0.029/0.029 \\
    ORB-SLAM3 stereo & 2.93 & 0.61 & 0.88 & 3.0\% & 10/30 & 0.21/0.32 & 0.38/0.38 & 0.43/0.48 & 0.20/0.27 & 0.10/0.10 & 0.37/0.37 & 0.048/0.048 \\
    ORB-SLAM3 mono & 16.03 (1/10\,\xmark) & 3.19 & (8/8\,\xmark) & 12$\times$$^\ast$ & 23/30 & 0.07/0.13 & 0.16/0.16 & 0.04/0.20 & 0.08/0.12 & 0.06/0.06 & 0.49/0.51 & 0.005/0.005 \\
    ORB-SLAM3 RGB-D-inertial & 6.99 (3/10\,\xmark) & 3.39 & 33.48 & 3.8$\times$ & 17/30 & 0.11/0.15 & (7/7\,\xmark) & 0.85/0.85 & 0.25/0.32 & (7/7\,\xmark) & 0.73/0.73 & 0.159/0.159 \\
    ORB-SLAM3 stereo-inertial & 3.92 (3/10\,\xmark) & 0.54 & 76.41 & 5.4$\times$ & 11/30 & 0.23/0.26 & 0.33/0.52 & 0.82/0.82 & 0.23/0.31 & 0.22/0.23 & 0.70/0.70 & 0.179/0.184 \\
    ORB-SLAM3 mono-inertial & (10/10\,\xmark) & 1.94 & 11.34 & 7.3$\times$$^\ast$ & 22/30 & 0.02/0.03 & 0.00/0.00 & 0.08/0.16 & 0.00/0.00 & 0.00/0.00 & 0.18/0.19 & -- \\
    RTAB-Map RGB-D + ext. & -- & 1.41 & 1.95 & 4.9\%$^\ast$ & 0/30 & 0.21/0.26 & 0.21/0.47 & 0.68/0.71 & 0.29/0.36 & 0.14/0.14 & 0.79/0.79 & 0.174/0.174 \\
    RTAB-Map stereo + ext. & 2.99 & 1.61 & 2.11 & 2.6\% & 0/30 & 0.22/0.24 & 0.26/0.40 & 0.66/0.67 & 0.30/0.35 & 0.10/0.10 & 0.76/0.77 & 0.169/0.169 \\
    RTAB-Map RGB-D + Basalt & -- & 1.41 & 2.34 & 9.4\%$^\ast$ & 0/30 & 0.21/0.26 & 0.24/0.46 & 0.56/0.65 & 0.29/0.36 & 0.13/0.13 & 0.77/0.78 & -- \\
    RTAB-Map stereo + Basalt & 3.57 & 1.61 & 2.19 & 3.6\% & 0/30 & 0.22/0.24 & 0.21/0.36 & 0.66/0.69 & 0.30/0.35 & 0.10/0.10 & 0.76/0.76 & -- \\
    RTAB-Map RGB-D, own VO & -- & 5.16 & 4.09 & 8.8\%$^\ast$ & 2/30 & 0.09/0.16 & 0.63/0.70 & 0.21/0.31 & 0.28/0.37 & 0.13/0.13 & 0.55/0.59 & -- \\
    RTAB-Map stereo, own VO & 6.29 & 4.51 & 1.23 & 3.4\% & 2/30 & 0.23/0.29 & 0.58/0.60 & 0.17/0.45 & 0.28/0.38 & 0.10/0.10 & 0.71/0.74 & -- \\
    RTAB-Map RGB-D, own VIO & 37.52 & 5.07 & 3.39 & 7.2\% & 2/30 & 0.09/0.16 & 0.56/0.64 & 0.54/0.72 & 0.29/0.38 & 0.13/0.13 & 0.75/0.78 & 0.087/0.101 \\
    RTAB-Map stereo, own VIO & 6.64 & 4.49 & 0.82 & 3.8\% & 2/30 & 0.23/0.29 & 0.64/0.64 & 0.18/0.54 & 0.28/0.36 & 0.10/0.10 & 0.71/0.75 & 0.077/0.087 \\
    MASt3R-SLAM mono & 66.08 (9/10\,\xmark) & 0.85 & (8/8\,\xmark) & 4.0$\times$$^\ast$ & 15/30 & 0.13/0.13 & (7/7\,\xmark) & 0.29/0.34$^{b}$ & 0.25/0.25$^\ddagger$ & (7/7\,\xmark) & 0.60/0.65 & -- \\
    VGGT-SLAM 2.0 mono & 48.35 (1/10\,\xmark) & 3.51 & 3.49 & 26$\times$ & 5/30 & 0.13/0.21$^{a}$ & 0.15/0.21 & 0.36/0.54 & 0.35/0.43 & 0.23/0.24 & 0.54/0.70 & 0.570/0.575 \\
    LingBot-Map mono$^\dagger$ & 28.54 & 3.36 & 4.49 & 11$\times$ & 0/30 & 0.22/0.35 & 0.21/0.49 & 0.40/0.60 & 0.29/0.36 & 0.33/0.43 & 0.47/0.51 & 0.053/0.077 \\
    AMB3R-SLAM mono & 24.31 & 1.94 & 2.26 & 36\% & 0/30 & 0.13/0.21 & 0.42/0.47 & 0.76/0.83 & 0.23/0.28 & 0.27/0.27 & 0.65/0.65 & 0.155/0.155 \\
    AMB3R-SLAM stereo & 59.46 & 2.68 & 12.23 & 29\% & 0/30 & 0.16/0.23 & 0.02/0.09 & 0.76/0.82 & 0.17/0.19$^\ddagger$ & 0.21/0.21$^\ddagger$ & 0.65/0.65 & -- \\
    AMB3R-SLAM RGB-D & -- & 2.61 & 4.33 & 24\%$^\ast$ & 0/30 & 0.07/0.18 & 0.07/0.29 & 0.74/0.82 & 0.12/0.17$^\ddagger$ & 0.32/0.32$^\ddagger$ & 0.65/0.65 & -- \\
    \bottomrule
  \end{tabular}
\end{table*}

\end{document}